\RequirePackage{fontspec}
\defaultfontfeatures[inconsolata]{UprightFont=Inconsolatazi4-Regular.otf,
  BoldFont=Inconsolatazi4-Bold.otf}
\documentclass[sigconf,nonacm]{acmart}
\newif\ifKUAFUsinglecolumn
\KUAFUsinglecolumntrue
\definecolor{paperLinkBlue}{HTML}{1673D1}
\AtEndPreamble{\hypersetup{colorlinks=true,
  linkcolor=paperLinkBlue, citecolor=paperLinkBlue,
  urlcolor=paperLinkBlue, filecolor=paperLinkBlue}}
\setcopyright{none}
\acmDOI{}
\acmISBN{}
\acmConference{}{}{}
\usepackage{tabularx}
\usepackage{array}
\usepackage{fancyvrb}
\usepackage{afterpage}
\newcommand{\paperPinnedFigure}[2]{%
  \par\noindent\begin{minipage}{\textwidth}
    \edef\paperSavedFigure{\number\value{figure}}%
    \setcounter{figure}{\numexpr#1-1\relax}%
    \centering
    #2%
    \setcounter{figure}{\paperSavedFigure}%
  \end{minipage}\par\addvspace{\intextsep}}
\newcommand{\paperFigureTwo}{\paperPinnedFigure{2}{%
\includegraphics[width=\textwidth]{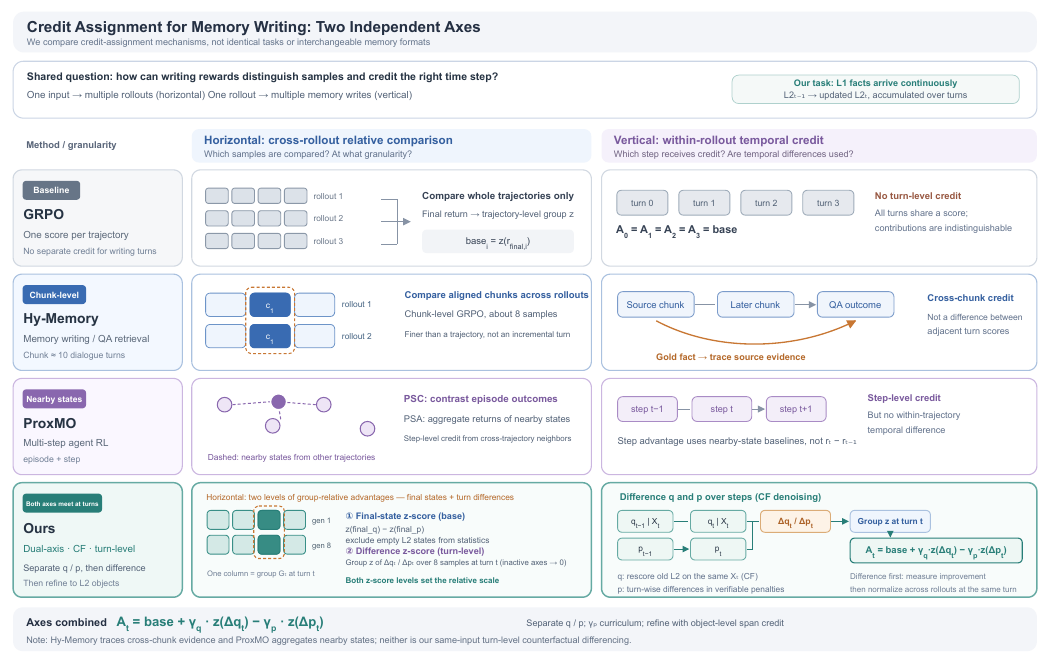}
\captionof{figure}{\textbf{Figure 2: Two-dimensional positioning of credit-assignment methods.} The horizontal axis represents cross-trajectory group-relative comparisons between samples generated from the same prompt. The vertical axis represents temporal differencing or attribution across turns within a trajectory. GRPO broadcasts trajectory-level credit; Hy-Memory refines attribution to chunks; ProxMO reduces variance using proximal states but lacks turn-level differencing. KuaFu-Credit, shown in the Ours row, operates at turn-level granularity along both dimensions and further refines credit to individual L2 objects.}
\Description{Two-dimensional positioning of credit-assignment methods}
\label{fig:2}}}
\newcommand{\paperFigureThree}{\paperPinnedFigure{3}{%
\includegraphics[width=\textwidth]{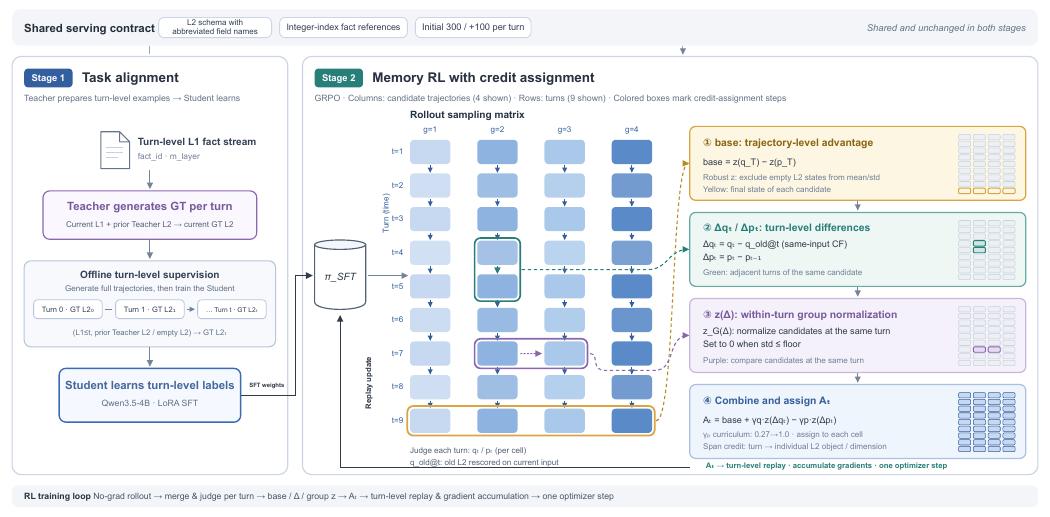}
\captionof{figure}{\textbf{Figure 3: Two-stage training pipeline.} In Stage 1, a teacher prepares supervised examples turn by turn along the L1 fact stream, and a student performs task-alignment SFT. Stage 2 is memory RL with explicit credit assignment: a rollout matrix, with candidates along the horizontal axis and turns along the vertical axis, is scored turn by turn. Three processing levels---trajectory-level base, temporal differencing, and within-group z-score normalization---produce turn-level advantages A\_t. Each of the four steps on the right uses a miniature matrix to indicate the specific matrix block on which it operates.}
\Description{Two-stage training pipeline}
\label{fig:3}}}
\newcommand{\paperFigureFour}{\paperPinnedFigure{4}{%
\includegraphics[width=\textwidth]{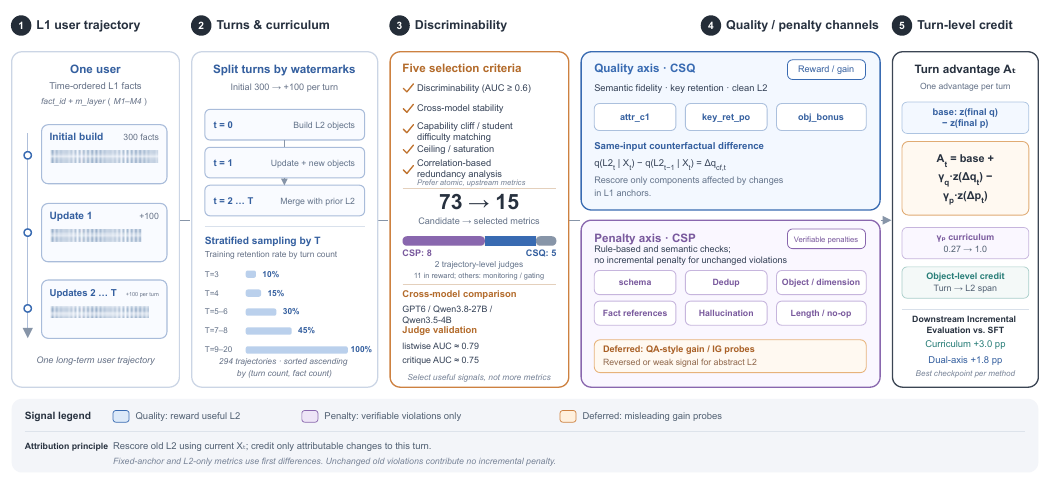}
\captionof{figure}{\textbf{Figure 4: Reward signal construction pipeline.} Starting from 73 candidate metrics, we separate CSQ and CSP axes and apply five criteria---discriminative power, stability, difficulty cliffs, ceilings, and correlation-based source tracing---to obtain 15 effective signals: 8 CSP signals, 5 turn-level CSQ components, and 2 trajectory-level judge overlays. These constitute the reward signal set used in RL training.}
\Description{Reward signal construction pipeline}
\label{fig:4}}}
\newcommand{\paperScheduleFigures}{%
  \afterpage{\afterpage{\afterpage{%
    \paperFigureTwo
    \afterpage{\afterpage{%
      \paperFigureThree
      \afterpage{\afterpage{\paperFigureFour}}}}}}}}
\newcommand{\papersectionthree}[1]{%
  \subsubsection*{#1}\leavevmode\par\nobreak\smallskip}
\newcolumntype{L}[1]{>{\raggedright\arraybackslash}p{#1}}
\usepackage[most]{tcolorbox} %
\usepackage{amssymb} %
\usepackage{marvosym} %

\definecolor{panelBack}{HTML}{F1F4F7}
\definecolor{panelRule}{RGB}{130,136,145}
\newtcolorbox{topmatterBox}{
    enhanced,
    colback=panelBack,
    colframe=panelBack,
    boxrule=0pt,
    frame hidden,
    arc=3mm,
    boxsep=0pt,
    left=6mm, right=6mm, top=5mm, bottom=4mm,
    before skip=4mm, after skip=0mm,
    notitle
}
\newcommand{\headerlogo}{%
  \includegraphics[trim={32.8 43.5 23.4 42.3}, clip,
                   height=4mm]{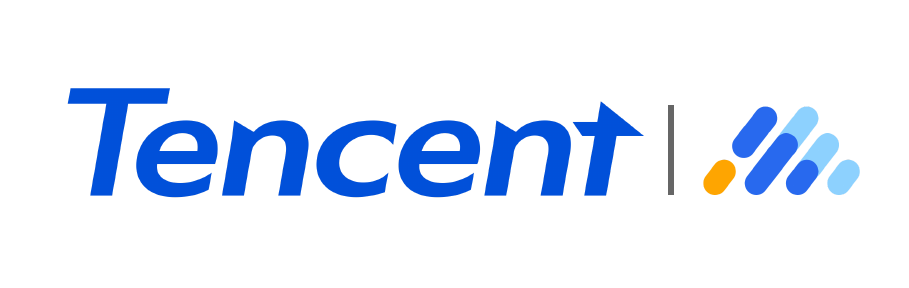}}

\newcommand{\panelnamefont}{\normalsize\bfseries}
\newcommand{\panelaffilfont}{\small}
\newcommand{\panelmailfont}{\ttfamily\footnotesize}
\makeatletter
\ifKUAFUsinglecolumn
  \let\KUAFU@printtopmatter\@printtopmatter
  \def\@printtopmatter{%
    \begingroup
      \def\ACM@format@nr{0}%
      \KUAFU@printtopmatter
    \endgroup}
\fi
\newbox\KUAFU@titlebx %
\let\@mktitle\@mktitle@i
\def\@titlefont{\LARGE\bfseries}
\def\@mkauthors{\global\setbox\KUAFU@titlebx=\box\mktitle@bx} %
\def\@mkteasers{%
  \global\setbox\mktitle@bx=\vbox{%
    \hsize=\textwidth \linewidth=\textwidth \columnwidth=\textwidth
    \noindent\headerlogo\par
    \vskip 1.25mm %
    {\color{panelRule}\hrule height 1.2pt}%
    \vskip 4.75mm %
    \box\KUAFU@titlebx %
    \begin{topmatterBox}
      \setlength{\parindent}{0pt}%
      \authorpanel               %
      \medskip
      \noindent{\small\ignorespaces\@abstract\par}  %
      \vspace{\baselineskip}%
      \noindent{\small\abstractmetapanel}\par
      \medskip
      {\color{panelRule}\hrule height 0.4pt}%
      \smallskip
      \noindent{\small\authornotepanel}\par
    \end{topmatterBox}
    \vskip 3.5mm %
  }%
  \global\let\KUAFU@concepts\@concepts %
  \global\let\KUAFU@keywords\@keywords %
  \global\let\@mkabstract\@empty
  \global\@ACM@printccsfalse
  \global\let\@concepts\@empty
  \global\let\@keywords\@empty}
\let\KUAFU@printendtopmatter\@printendtopmatter
\def\@printendtopmatter{%
  \global\let\@concepts\KUAFU@concepts %
  \global\let\@keywords\KUAFU@keywords %
  \hypersetup{pdfsubject={\@concepts}, pdfkeywords={\@keywords}}%
  \KUAFU@printendtopmatter}
\makeatother

\title[KuaFu-Credit]{KuaFu-Credit: Reward-Penalty Decoupling and Turn-Level Differencing for Credit Assignment in Long-Horizon RL with Lifelong User Memory}
\newcommand{\authorpanel}{%
  {\panelnamefont
    \mbox{Lin Zhu$^*$\textsuperscript{\Letter}},
    \mbox{Jiahao Hui$^*$},
    \mbox{Junxiu Chen$^*$},
    \mbox{Xining Ran$^*$},
    \mbox{Qiujia Ji},
    \mbox{Yishen Hu},
    \mbox{Siyuan Zhang},
    \mbox{Jingdong Shu},
    \mbox{Zetai Jiang},
    \mbox{Yiyi Chen},
    \mbox{Tian Tian},
    \mbox{Yeshou Cai},
    \mbox{Gong Chen},
    \mbox{Haijie Gu},
    \mbox{Jie Jiang}\par}
  \smallskip
  {\panelaffilfont Tencent\par}
  \smallskip
  {\panelmailfont\raggedright
    \{techzhu, jiahaohui, xiujxchen, xiningran, qiujiaji, eastonhu,
    siyuanzhang, breezeshu, zetaijiang, evelynechen, peggytian,
    showcai, natchen, jerrickgu, zeus\}@tencent.com\par}
}
\newcommand{\abstractmetapanel}{%
  \textbf{Date:} November 26, 2026\par
  \textbf{Keyword:} Long-Horizon Reinforcement Learning; Credit Assignment;
  Lifelong User Memory; Reward-Penalty Decoupling\par
  \textbf{Project:} \url{https://china10s.github.io/KuaFu-Credit-Reward-Penalty-Decoupling-and-Turn-Level-Differencing-for-Credit-Assignment/}\par}
\newcommand{\authornotepanel}{%
  $^*$\,Equal contribution. \quad
  \textsuperscript{\Letter}\,Corresponding author: Lin Zhu (techzhu@tencent.com).}
\renewcommand{\shortauthors}{Zhu et al.}
\makeatletter
\gdef\authors{Lin Zhu, Jiahao Hui, Junxiu Chen, Xining Ran, Qiujia Ji, Yishen Hu, Siyuan Zhang, Jingdong Shu, Zetai Jiang, Yiyi Chen, Tian Tian, Yeshou Cai, Gong Chen, Haijie Gu, Jie Jiang}
\makeatother
\begin{document}
\begin{abstract}
\textbf{Abstract}\par
Advertising, recommendation, and commercial agents all depend on understanding users. Yet raw user behavior spans domains such as videos, articles, and ad conversions, with an extremely low signal-to-noise ratio that makes it difficult to convert these behaviors directly into reusable user-understanding assets. A lifelong user memory system progressively distills massive streams of implicit behavior (L0) into trustworthy, traceable facts (L1), then aggregates them across windows into structured episodic memory objects (L2) representing interests, tasks, scenarios, entities, and role-related context. This is inherently a long-horizon, multi-turn, incremental sequential decision-making task: as new facts arrive at each turn, the system must continually construct and update its memory bank. When this process is formulated as multi-turn reinforcement learning, conventional GRPO concatenates all turns in a trajectory into a single long sequence and assigns them a shared trajectory-level reward. This creates three challenges for turn-level credit assignment: indistinguishable contributions across turns, contamination from inherited memory, and entanglement between quality and penalty signals within a single scalar.

We propose \textbf{KuaFu-Credit}, a \textbf{reward-penalty-decoupled} framework for turn-level credit assignment through differencing. It decomposes each turn\textquotesingle{}s advantage into a trajectory-level baseline and turn-level difference terms along separate quality and penalty axes. The quality axis (q) and penalty axis (p) are tracked separately, and marginal differences are computed at each turn. Building on this decomposition, \textbf{counterfactual differencing} re-evaluates the previous turn\textquotesingle{}s memory objects (L2) using the current turn\textquotesingle{}s input, holding the evaluation input fixed to remove contamination from inherited memory and noise from changing inputs, leaving only the current turn\textquotesingle{}s true incremental contribution. A \textbf{\(\gamma_p\) curriculum schedule} further counteracts collapse to empty memory output induced by the incentive to write less to incur fewer penalties. Turn-level advantages can also be refined through span credit and assigned to individual memory objects updated in that turn, preventing good objects from being wrongly penalized and bad objects from receiving undeserved credit.

We conduct multi-turn RL experiments on an SFT-tuned Qwen3.5-4B model. Using KuaFu-Credit as the full method, we ablate its core components---turn-level differencing, dual-axis decoupling, and the \(\gamma_p\) curriculum---and compare it with ProxMO, an external state-of-the-art credit-assignment method. The results show that \textbf{the value of a credit-assignment mechanism depends strongly on task difficulty}: KuaFu-Credit consistently leads on moderately difficult tasks, while its \(\gamma_p\) curriculum variant overtakes it on longer tasks. Ablations without turn-level differencing or dual-axis decoupling consistently rank last in key-information retention on long trajectories. In downstream incremental evaluation, KuaFu-Credit improves over the SFT base model by 1.8 percentage points, increasing to 3.0 percentage points with the \(\gamma_p\) curriculum; removing dual-axis decoupling instead reduces performance by 0.7 percentage points. Together, the ablations demonstrate the effectiveness of axis-wise differencing, counterfactual noise removal, and curriculum scheduling for multi-turn user memory construction---a long-horizon setting with dense rewards and no natural stage boundaries.
\end{abstract}
\maketitle
\paperScheduleFigures

\suppressfloats[t]
\begin{figure*}[!t]
\centering
\includegraphics[width=\textwidth]{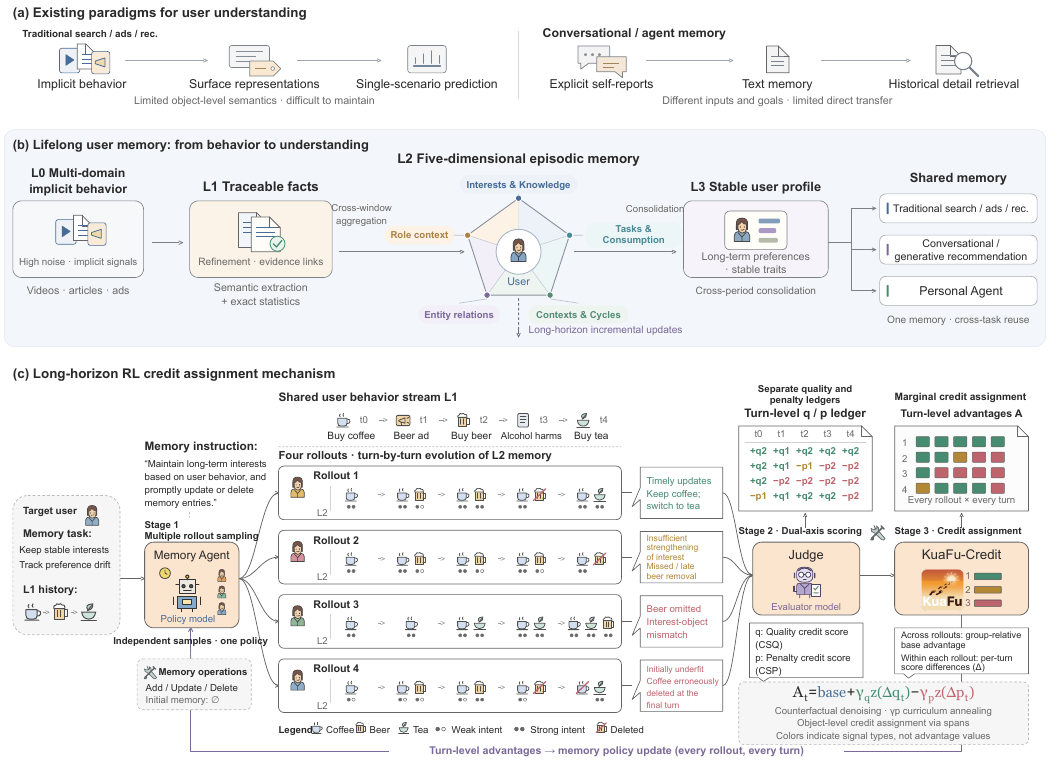}
\caption{\textbf{Figure 1: Overview of lifelong user memory and KuaFu-Credit credit assignment.} (a) Two existing paradigms for user understanding. Traditional search, advertising, and recommendation systems use shallow representations of implicit behavior for single-task prediction; they provide insufficient object-level semantics and are difficult to maintain continually. Conversational and agent memory systems use explicit user statements and textual memories to retrieve historical details; their inputs and objectives differ from ours, limiting direct transfer. (b) Lifelong user memory: implicit behavior across domains (L0) is distilled through semantic extraction and exact statistics into traceable facts (L1), which are aggregated into five dimensions of episodic memory (L2)---interest knowledge, consumption tasks, recurring scenarios and routines, entity relations, and role-related context---and ultimately into a stable user profile (L3) for multiple downstream uses. The pentagon illustrates the structure; it is not a radar chart of measured metrics. (c) KuaFu-Credit: the same memory policy samples multiple candidate trajectories for each user. At each turn, the policy updates memory using new facts, and an independent evaluation model produces a quality score (CSQ) and a penalty score (CSP). These scores are tracked separately across turns and combined through differencing into turn-level advantages \(A_t\), which are then used to update the memory policy.}
\Description{Overview of KuaFu-Credit}
\label{fig:1}
\end{figure*}

\section*{1 Introduction}\label{sec:introduction}

\subsection*{1.1 Background}\label{sec:background}

Existing advertising and recommendation systems primarily represent users through discrete profile tags, textual interest summaries, or end-to-end models over long behavior sequences. Although these representations support coarse-grained targeting and immediate click-through-rate prediction, they largely record behavior or compress it superficially, rather than producing stable, structured, and traceable user-understanding assets. Discrete tags are coarse-grained and slow to update. Single-paragraph interest summaries capture long-term preferences but blur the boundaries between interests, their underlying motivations, the strength of user engagement, and the user\textquotesingle s current decision stage. Long behavior sequences preserve raw details but have an extremely low signal-to-noise ratio and lack directly reusable object-level semantic representations. With the introduction of large language models and commercial agents, downstream systems urgently need more than features for black-box scoring: they need a unified user-memory asset that continually evolves, supports on-demand retrieval and evidence tracing, and can be shared across search, advertising, recommendation, and agents.

Mainstream conversational and agent memory systems, such as Mem0, MemGPT, and Hy-Mem, also cannot be directly transferred to address our core problem. They operate on explicit statements in high-signal chat conversations, store flat textual memories, and serve conversational agents by retrieving and reproducing historical details. In contrast, our inputs are massive streams of implicit behavior (L0) spanning more than ten domains, including videos, articles, and ad conversions. Casual entertainment browsing is mixed with strong conversion intent. The goal is not to recount an activity log, but to disentangle the diverse motivations and consumption intents underlying these behaviors.

To this end, we construct an L0→L1→L2→L3 lifelong user memory system. We first use behavior-intensity-based admission criteria together with LLM-based semantic extraction and exact programmatic statistics to distill noisy behaviors into hallucination-free, traceable facts (L1). We then aggregate these facts across windows into five types of structured episodic objects (L2): interest knowledge, consumption tasks, recurring scenarios and routines, entity relations, and role-related context. Turn-level reward-penalty decoupling and counterfactual credit assignment maintain the quality of long-horizon incremental memory evolution. Unlike conventional conversational memory, whose use is limited to insertion into the chat context, this system supports multiple downstream uses. It produces structured features such as roles, scenarios, and price preferences, and annotates high-value signals in raw long behavior sequences to strengthen traditional search, advertising, and recommendation models. It also integrates with LLM4Rec and commercial agents to compensate for the incomplete view provided by short-term browsing sequences, transforming fragmented behavior into a reusable, maintainable long-term user asset that can be used across all downstream domains.

Memory construction consists of two stages, referred to below as the \textbf{construction stage} and the \textbf{maintenance stage} according to their training roles. The \textbf{full-history step} constructs the initial memory bank from the first K0=300 L1 facts in a single pass. At each subsequent \textbf{incremental step}, every 100 newly arriving L1 facts are combined with retrieved historical L1 facts and historical L2 objects to update existing memories and produce new memory objects. \textbf{The RL optimization target in this paper is the L2 memory construction model in this pipeline.} The central challenge is to assign trajectory-level rewards accurately to the L2 updates performed at each turn of incremental construction.

\subsection*{1.2 Motivation}\label{sec:motivation}

Incremental lifelong user memory construction is a multi-turn sequential decision-making task with T steps. It naturally encounters three credit-assignment challenges, each directly targeted by our method:

\noindentparagraph*{Indistinguishable turn-level contributions.} GRPO concatenates T turns into a single long sequence and assigns them a shared trajectory-level reward. Correct and incorrect updates at individual turns cannot be incentivized separately, reducing learning over the entire trajectory to a form of supervised fitting.
\noindentparagraph*{Contamination from inherited memory: the score of the previous memory state carries over to the current turn.} Each turn incrementally updates the preceding L2 state, so the quality of earlier updates propagates through existing L2 objects into the current reward. Even a correct action at a child node is penalized if the inherited memory is poor; conversely, it may receive undeserved credit from a strong inherited state. Raw differencing cannot distinguish the score of existing memory from the current turn\textquotesingle s true incremental contribution. This is the deeper mechanism underlying the first challenge.
\noindentparagraph*{Entangled quality and penalty signals.} The scalar reward \texttt{reward =\allowbreak{} q − p} combines two qualitatively different components. Their relative contributions change during training: violations are frequent early on, causing penalties to dominate, whereas quality scores rise later. There is no constraint maintaining a fixed balance. Once penalties temporarily outweigh quality gains, the model gravitates toward writing less to avoid penalties: empty L2 output entails no violations and therefore no deductions, overwhelming the memory-quality signal.

\subsection*{1.3 Research Questions}\label{sec:research-questions}

We investigate four research questions:

\noindentparagraph*{RQ1:} Does turn-level credit assignment through differencing provide measurably greater differentiation between advantages than trajectory-level broadcasting?
\noindentparagraph*{RQ2:} Why must quality (q) and penalty (p) be tracked along separate axes? Where does differencing a single combined scalar fail?
\noindentparagraph*{RQ3:} Can same-input counterfactual differencing---re-evaluating the previous L2 state under the current input---remove contamination from inherited memory and quantify the current turn\textquotesingle s true incremental contribution?
\noindentparagraph*{RQ4:} Does a curriculum schedule on the penalty axis improve performance by counteracting collapse to empty memory output?

\subsection*{1.4 Contributions}\label{sec:contributions}

Our main contributions are as follows:

\noindentparagraph*{Dual-axis turn-level advantage decomposition, the core of KuaFu-Credit.} We propose \texttt{A\_\allowbreak{}t =\allowbreak{} base + γ\_\allowbreak{}q·z(\allowbreak{}Δq\_\allowbreak{}t) − γ\_\allowbreak{}p·z(\allowbreak{}Δp\_\allowbreak{}t)}, where z denotes within-group normalization across samples at the same turn. This combines two orthogonal dimensions of credit assignment: \textbf{horizontal}, group-relative comparisons across trajectories (trajectory-level group z-scores in \texttt{base} and turn-level group z-scores of the differences), and \textbf{vertical}, turn-level differencing (\texttt{Δq\_\allowbreak{}t}; see Section 4.4 for the counterfactual definition). Both operate at turn-level granularity. Quality and penalties are tracked separately to decouple quality credit from penalty credit at its source (RQ1 and RQ2).
\noindentparagraph*{Counterfactual differencing.} We introduce \texttt{Δq\_\allowbreak{}cf\_\allowbreak{}t =\allowbreak{} q\_\allowbreak{}turn{[}t{]} − q\_\allowbreak{}old\_\allowbreak{}at\_\allowbreak{}t}, which re-evaluates the previous L2 state using the current turn\textquotesingle s input. This removes the carryover of inherited-memory scores and noise from changing inputs, retaining only the current turn\textquotesingle s controllable contribution. This is the definition of Δq used in the experiments (RQ3).
\noindentparagraph*{\(\gamma_p\) curriculum scheduling.} The penalty mixing weight is scheduled from weak to strong during training: weak penalties encourage exploration during construction, while stronger penalties tighten constraints during maintenance. This counteracts collapse to empty memory output induced by the incentive to write less to incur fewer penalties (RQ4).
\noindentparagraph*{Object-level credit assignment.} Span credit further allocates turn-level advantages to individual L2 objects, using \(A_{t,k} = A_t\cdot(1+\gamma_o\cdot\mathrm{sign}(A_t)\cdot\hat{s}_k)\). The weights are driven by reward components assessed per object, including obj\_pen, obj\_bad, and bad\_evidence, making the credit signal object-level in its construction.
\noindentparagraph*{A discriminative-power-driven methodology for reward metric selection.} We use five criteria---discriminative power (disc), stability, difficulty cliffs, ceilings, and correlation-based source tracing---to select 15 effective signals from 73 candidates: 8 CSP signals covering weighted penalties, veto gates, and monitoring checks; 5 turn-level CSQ components; and 2 trajectory-level judge overlays. We also provide a principle for constructing the CSP penalty axis using only verifiable criteria.

\section*{2 Related Work}\label{sec:related-work}

\subsection*{2.1 RLHF and Process Supervision}\label{sec:rlhf-and-process-supervision}

GRPO~\cite{shao2024deepseekmath} and PPO~\cite{schulman2017ppo} are widely used algorithms for aligning large language models. GRPO replaces a value function with group-relative advantages, substantially reducing training costs. Comparisons between process supervision (PRM) and outcome supervision (ORM) show that fine-grained supervision over multi-step reasoning significantly improves learnability and interpretability. This directly motivates turn-level rather than trajectory-level credit assignment in our setting.

\subsection*{2.2 Long-Horizon Agents}\label{sec:long-horizon-agents}

\noindentparagraph*{BEACON}~\cite{wang2026beacon} partitions trajectories at milestones and uses dual-scale advantage estimation to prevent distant failures from corrupting local evaluation (92.9\% success on ALFWorld versus 53.5\% for GRPO).
\noindentparagraph*{GiGPO}~\cite{feng2025gigpo} combines episode-level group-relative advantages with finer-grained relative advantages from anchor-state groups, hierarchically capturing global trajectory quality and local step effectiveness. Our \texttt{base + Δ} hierarchy follows the same principle, but further separates the local term into CSQ and CSP axes.
\noindentparagraph*{ProxMO}~\cite{fang2026proxmo} uses proximal state aggregation (PSA) and proximal state contrast (PSC) to suppress cross-trajectory variance. Its advantages come from counterfactual comparisons between similar states, rather than temporal differencing across turns. It is our external comparison method (exp5).
\noindentparagraph*{TRACE}~\cite{tao2026trace} converts the log-probability of a gold answer under a frozen reference model into a log-ratio state value, whose temporal difference serves as the turn-level reward, without a critic or process labels. It also performs turn-level credit assignment, but its state value depends on gold-answer log-probabilities. Our setting has no gold L2 output; rewards instead come from an axis-separated rubric ledger, and we use GRPO group-relative comparisons rather than differences in reference-model values.
\par\noindent Classical approaches, including eligibility traces, RUDDER~\cite{arjona2019rudder}, hindsight credit assignment, and optimal-transport-based credit assignment, mainly redistribute rewards over time within a single trajectory, without cross-trajectory group-relative comparisons.

\subsection*{2.3 Lifelong and Personalized Memory}\label{sec:lifelong-and-personalized-memory}

Memory-augmented language models, retrieval augmentation, and memory distillation are major approaches to lifelong and personalized memory. The following studies inform our approach to RL-based memory writing and long-horizon memory construction:

\noindentparagraph*{Hy-Memory-30B-A3B}~\cite{fei2026hymemory} uses a two-stage memory-writing RL procedure with chunk-level probes, ORM-based utility, and gold-fact attribution. Like our work, it addresses credit assignment for memory writing. However, horizontal credit assignment reaches only chunk-level rather than turn- or object-level granularity, while vertical attribution relies on tracing gold facts rather than turn-level differencing. It also lacks separate q/p axes.
\noindentparagraph*{RubricEM}~\cite{li2026rubricem} combines meta-RL with rubric-guided policy decomposition and uses stage-structured GRPO for fine-grained credit assignment. Both methods use rubrics for credit assignment, but RubricEM relies on explicit stage segmentation, whereas incremental memory construction has no natural stage boundaries.
\noindentparagraph*{ARL-RR}~\cite{lan2026arlrr} avoids collapsing multidimensional rubrics into a single scalar and alternates optimization across semantic meta-classes. This shares our motivation for keeping q/p axes separate rather than scalarizing them, but alternating optimization cannot simultaneously balance quality and penalties within the same turn.
\noindentparagraph*{GraSP}~\cite{xia2026grasp} uses graph-structured skill composition and memory as a source for skill retrieval, complementing our focus on long-horizon memory construction.
\noindentparagraph*{KuaFu}~\cite{hui2026kuafu} is an industrial long-behavior compression system that compresses user behaviors at billion scale into reusable item-level representations. Four-stage progressive training, including hallucination-aware RL, optimizes fidelity and downstream utility. It shares our goal of turning long behavior histories into structured user understanding and our use of RL to suppress hallucinations. However, it compresses behavior into general-purpose item-level representations and uses RL only for final calibration, whereas we construct user-profile-level semantic memory objects and make turn-level credit assignment the core training mechanism.

\subsection*{2.4 Positioning Relative to Existing Methods}\label{sec:positioning-relative-to-existing-methods}

Figure 2 positions our method and three representative approaches along two orthogonal dimensions: horizontal cross-trajectory group-relative comparison and vertical temporal differencing or attribution. \textbf{GRPO} broadcasts a trajectory-level advantage to all turns, leaving their individual contributions indistinguishable. \textbf{Hy-Memory} refines attribution to the chunk level, with roughly ten turns per chunk, but not to individual turns; it also relies on tracing gold facts across chunks. \textbf{ProxMO} uses neighboring states to reduce cross-trajectory variance but does not perform temporal differencing along the vertical dimension. \textbf{KuaFu-Credit} reaches turn-level granularity in both horizontal group-relative comparison and vertical same-input counterfactual differencing, and further refines credit to individual objects (turn × L2 object). Among methods that reach turn-level granularity in both dimensions, ours is one of the few that further supports object-level credit assignment.

\stepcounter{figure}

\section*{3 Problem Formulation}\label{sec:problem-formulation}

\subsection*{3.1 Task Formulation}\label{sec:task-formulation}

We formulate user memory construction as a Markov decision process (MDP):

\noindentparagraph*{State} \texttt{s\_\allowbreak{}t}: the L1 facts consumed up to turn t, the current L2 snapshot, and the current input block.
\noindentparagraph*{Action} \texttt{a\_\allowbreak{}t}: \texttt{objects} for the full-history turn, and \texttt{updates + new\_\allowbreak{}objects} for incremental turns.
\noindentparagraph*{State transition:} a deterministic merge layer updates existing objects and merges new objects into the memory bank. Our method leaves this layer unchanged.
\noindentparagraph*{Trajectory} \texttt{τ =\allowbreak{} (\allowbreak{}s\_\allowbreak{}0, a\_\allowbreak{}0, r\_\allowbreak{}0, ..., s\_\allowbreak{}T, a\_\allowbreak{}T, r\_\allowbreak{}T)}, where T is determined by exhaustion of the facts or by \texttt{max\_\allowbreak{}turns}.

\subsection*{3.2 Reward Structure: CSQ and CSP Axes}\label{sec:reward-structure-csq-and-csp-axes}

The total reward is decomposed into two axes: \textbf{Credit-Score Quality (CSQ)} and \textbf{Credit-Score Penalty (CSP)}. The quality axis q measures semantic consistency, key-information retention, abstraction, and related properties. The penalty axis p measures object violations, hallucinated references, deduplication, and related properties. Although \texttt{r =\allowbreak{} q − p}, \textbf{the two axes are tracked separately rather than collapsed into a single scalar ledger}. Section 4.2 describes component selection, weights, and the selection methodology; Section 4.3 details advantage composition through the baseline, differences, and z-score normalization.

\subsection*{3.3 Formal Definition of Turn-Level Credit Assignment}\label{sec:formal-definition-of-turn-level-credit-assignment}

A GRPO group consists of ng candidate trajectories τ₁,\ldots,τ\_ng sampled from the same prompt. Each trajectory i contains T\_i turns. \textbf{Turn-level credit assignment} assigns an advantage A\_t to each turn of each trajectory, so that individual turns receive update signals of different strengths in the policy gradient \texttt{∇J =\allowbreak{} E{[}Σ\_\allowbreak{}t A\_\allowbreak{}t · ∇log π(\allowbreak{}a\_\allowbreak{}t\textbar{}s\_\allowbreak{}t){]}}. We decompose A\_t as

\[
A_t = \mathrm{base} + \gamma_q \cdot z(\Delta q_t) - \gamma_p \cdot z(\Delta p_t)
\]

This formulation embodies three design constraints: \textbf{(C1) trajectory-level direction}: the trajectory\textquotesingle s overall quality relative to other samples in the group, represented by base; \textbf{(C2) turn-level marginal contribution}: the current turn\textquotesingle s true improvement over its predecessor, represented by Δq/Δp; and \textbf{(C3) scale comparability}: a common scale for turn-level differences and trajectory-level terms, provided by within-group z-scores. Sections 4.3--4.4 specify base and Δ, and Section 5.2 describes the five credit-assignment modes used in our experiments.

\section*{4 Method}\label{sec:method}

Figure 3 presents the complete two-stage training pipeline. In Stage 1, a teacher generates supervised examples turn by turn along the L1 fact stream, and a student learns from these examples through task-alignment SFT. Stage 2 performs memory RL with explicit credit assignment on top of the SFT model, combining per-axis within-group normalization of endpoint scores, turn-level differencing, same-turn group normalization, and KuaFu-Credit credit assignment.

\stepcounter{figure}

\subsection*{4.1 Overview: Two-Stage Training}\label{sec:overview-two-stage-training}

Training consists of two stages (Figure 3):

\noindentparagraph*{Stage 1: Task alignment through SFT.} A teacher, implemented by a larger model, generates complete supervised examples turn by turn along the L1 fact stream. At each turn, the input consists of the current L1 facts and the teacher\textquotesingle s previous L2 state, or an empty L2 state, and the output is the target L2 for that turn. The complete offline dataset is generated first, after which the student performs turn-wise supervised learning using Qwen3.5-4B with LoRA~\cite{hu2022lora} SFT. This stage only provides an initial policy aligned with the production input/output contract; it is not a contribution of this paper.
\noindentparagraph*{Stage 2: Memory RL with explicit credit assignment, the focus of this paper.} We apply GRPO to the SFT policy: sample multiple candidate trajectories per user without gradients, merge and judge memory at each turn, compose Aₜ through the three-level processing pipeline, and replay each turn to update the policy. This stage has four components: \textbf{data preparation}, including stratified sampling and curriculum ordering (Section 5.1); \textbf{reward specification}, including the CSQ/CSP structure and selection methodology (Sections 3.2 and 4.2); \textbf{credit assignment}, including base and turn-level differences (Sections 4.2--4.4; the five modes are described in Section 5.2); and turn-wise replay, with forward and backward passes performed separately per turn, gradients accumulated across turns, and one optimizer update per trajectory.

\begingroup
\small
\begin{Verbatim}[fontsize=\small]
rollout (no gradients): generate → merge → judge at each turn to obtain r_q^t / r_p^t
credit: base = z(r_q) − z(r_p)                   (trajectory level)
        A_t = base + γ_q·z(Δq_t) − γ_p·z(Δp_t)  (turn level; z is within-group normalization)
replay (with gradients): encode → forward → loss → backward independently for each turn;
        accumulate parameter gradients across turns; DeepSpeed steps only once, at the final turn
\end{Verbatim}
\par\endgroup

Appendix B describes the training implementation, including the harness sandbox, turn-wise replay, and co-location of training and inference.

\subsection*{4.2 Reward Signal Construction: Rubric Design and Selection}\label{sec:reward-signal-construction-rubric-design-and-selection}

\papersectionthree{4.2.1 Five Criteria Driven by Discriminative Power}\label{sec:five-criteria-driven-by-discriminative-power}

To determine which of 73 candidate metrics should enter the RL reward, we use five criteria driven by discriminative power:

\noindentparagraph*{Discriminative power (disc).} We generate L2 outputs using three models---GPT-6~\cite{openai2026gpt6sol}, Qwen3.8-27B~\cite{qwen2026qwen38model}, and Qwen3.5-4B~\cite{qwen2026qwen35}---and compute pairwise AUCs for GPT-6 versus 27B, 27B versus 4B, and GPT-6 versus 4B. We use 1−AUC for cost-type metrics and AUC for gain-type metrics. A metric must reach at least 0.6 to qualify.
\noindentparagraph*{Stability.} Discriminative power must be stable across model pairs, assessed using the maximum CV across the three models. Metrics with excessively large CVs are downweighted or discarded.
\noindentparagraph*{Difficulty cliffs: identifying whether a metric matches the student\textquotesingle s capability.} A cliff does not mean that any metric distinguishing a particular model pair must be rejected. Instead, it identifies whether the metric\textquotesingle s difficulty is appropriate for the current 4B student by locating the model pair at which discrimination emerges. If it occurs between \textbf{4B and 27B}, with 4B performing poorly and 27B performing well, the capability is attainable at the 27B scale. The 4B student therefore has a clear target to learn from: \textbf{the difficulty is appropriate, and the metric is usable}. If discrimination appears only between \textbf{27B and GPT-6 or still stronger models}, while 4B and 27B are similarly weak, even 27B has not acquired the capability. The 4B student is unlikely to learn it in the near term: \textbf{the metric is too difficult and is reserved for later targeted training on difficult examples}. Thus, the cliff criterion is not a curriculum difficulty bucket or a task-selection mechanism; it diagnoses whether a metric\textquotesingle s difficulty matches the student during metric selection.
\noindentparagraph*{Ceilings and saturation.} Metrics whose raw scores are uniformly zero or uniformly maximal, giving a constant AUC of 0.50, are retained only for monitoring against degeneration and cannot enter the reward.
\noindentparagraph*{Correlation-based source tracing (corr).} We remove redundancy among highly correlated metrics that pass the first four criteria. When two metrics are strongly correlated, \textbf{we retain the more atomic metric, closer to the source of the effect}, because it lies further upstream in the causal chain, supports clearer attribution, and offers less opportunity for reward hacking. For example, an atomic rubric detecting format anomalies may correlate strongly with the aggregate number of L2 objects, because format anomalies are often the main reason object counts decrease. We retain the format-anomaly rubric and discard the object-count metric. The reward then targets a controllable root cause rather than a downstream representation that can be manipulated indirectly by adding or removing objects.

The three candidate pools contain 12 checks from the v18 evaluation suite (Pool A), 49 RL reward components (Pool B), and 14 ground-truth-free metrics (Pool C): 75 candidates before deduplication and 73 afterward. Applying the five criteria retains \textbf{15 effective signals}: \textbf{8 cost-type signals on the CSP penalty axis}, most of which enter p\_turn with weights, while hard violations such as fact hallucination and plain-text output act as veto gates against degeneration; \textbf{5 CSQ quality-axis signals} of the gain type; and \textbf{2 trajectory-level judge overlays}, critique and listwise. The selection reveals several findings. CSP cost-type metrics have the highest acceptance rate because the 4B model makes frequent errors, naturally yielding discrimination. Nevertheless, CSQ retains core quality signals: semantic consistency \texttt{attr\_\allowbreak{}c1} (0.76), abstraction \texttt{abstractness} (0.76), and key-information retention \texttt{key\_\allowbreak{}ret\_\allowbreak{}po} (0.60) all pass the threshold. Aggregate coverage and count metrics are excluded through correlation-based source tracing: they correlate strongly with more atomic format-anomaly and reference-compliance rubrics but sit further downstream and can be manipulated by inflating counts. For example, GPT\textquotesingle s more concise outputs actually have fewer references per object. Ceiling metrics, including \texttt{l1\_\allowbreak{}fact\_\allowbreak{}id\_\allowbreak{}no\_\allowbreak{}hallucination}, serve only as gates against degeneration. Judge-based components, listwise and critique, were validated over eight iterations: MCQ/IG probes failed for six rounds, pairwise comparison then passed the threshold (AUC 0.67), listwise ranking performed best (actual AUC≈0.79), and critique reached 0.75.

Figure 4 summarizes the path from candidate metrics to final rewards in three steps: dual-channel signal construction with separate q/p axes, selection using the five discriminative-power criteria, and turn-level advantage composition.

\stepcounter{figure}

\noindentparagraph*{Why we exclude question-based gain evaluation from the reward: a difference from Hy-Memory.} We \textbf{do not include gain-oriented question-based evaluation}, such as behavior-prediction questions or IG probes measuring QA-style utility, \textbf{in the reward}. This decision follows the discriminative-power analysis: \texttt{gain\_\allowbreak{}user\_\allowbreak{}profile} (AUC 0.52--0.55) and \texttt{gain\_\allowbreak{}next\_\allowbreak{}behavior} (AUC 0.46--0.62) are either non-discriminative or saturated. We designed more than ten question types, including retrospective questions, negative examples, future prediction, recurrence, and abstention, and repeatedly revised them, but their discrimination remained absent or reversed. The underlying mechanism is that \textbf{stronger models are better at abstraction and generalization, whereas weaker models accumulate concrete facts verbatim. In prediction or recall questions, the judge effectively relies on lexical matching: weaker models that copy the source can match specific facts and answer correctly, whereas stronger models that abstract the evidence fail to match the exact wording.} Such gain-oriented questions inherently fail to measure the benefit of concise abstraction and may even reward the undesirable accumulation of raw facts. This distinguishes our setting from Hy-Memory. Hy-Memory targets QA-style memory retrieval, asking whether a specific question can be answered correctly, and thus relies heavily on gain-type attribution through ORM utility and gold facts. Our task constructs user memory for recommendation, where value lies in abstracting user profiles and preferences rather than reproducing source text. Quality signals therefore center on abstraction-related metrics such as \texttt{attr\_\allowbreak{}c1}, which measures semantic consistency anchored to actual facts (AUC 0.76), rather than question-based gains.

\papersectionthree{4.2.2 Structure of the Final Reward Components}\label{sec:structure-of-the-final-reward-components}

The selected \textbf{final reward components} directly instantiate the CSQ and CSP axes introduced in Section 3.2:

\noindentparagraph*{CSP penalty axis, p, with 8 signals.} Object-level violations and reference-compliance signals include bad objects, duplicate content, out-of-scope dimensions, bad evidence, invalid fact references, and schema violations. These combine deterministic rules with LLM-based semantic judgments. Six contribute to \texttt{p\_\allowbreak{}turn} with weights, hallucinated references act as a veto gate against degeneration, and one signal is used only for monitoring.
\noindentparagraph*{CSQ quality axis, q, with 5 independent components and 2 trajectory-level judge signals.} The core components are \textbf{semantic consistency}, assessing whether a summary faithfully reflects its cited facts (AUC 0.76), and \textbf{key-information retention}, measuring the proportion of high-value facts cited, weighted by behavior-value strata M1--M4 with M3/M4 treated as key facts (AUC 0.60). These are supplemented by the proportion of clean objects and the quality of evidence references. At the trajectory level, listwise within-group ranking contributes to base, while the absolute critique score is used only for diagnosis. Abstraction is monitored only.
\noindentparagraph*{Composition.} Independent components are combined into two axis totals: \texttt{q\_\allowbreak{}turn =\allowbreak{} Σ w\_\allowbreak{}i·q\_\allowbreak{}i}, the turn-level quality score, and \texttt{p\_\allowbreak{}turn =\allowbreak{} Σ p\_\allowbreak{}j}, the turn-level penalty score. The final turn-level reward is \texttt{r =\allowbreak{} q\_\allowbreak{}turn − p\_\allowbreak{}turn =\allowbreak{} CSQ − CSP}. Eleven signals actually enter the reward: 6 on the p axis, 4 on the q axis, and 1 at the trajectory level. The remaining signals are retained for monitoring or as gates against degeneration.

\noindentparagraph*{Scope of counterfactual differencing (cf).} Counterfactual differencing is meaningful only for channels whose L1 anchors change across turns, such as key-information retention. Components with fixed anchors, including semantic consistency and hallucination-related metrics, and purely L2-structural components, including clean-object ratios, abstraction, and deduplication, use ordinary first-order differences.

\subsection*{4.3 RL Stage: Robust Computation of the Trajectory-Level Baseline}\label{sec:rl-stage-robust-computation-of-the-trajectory-level-baseline}

\noindentparagraph*{Optimization objective.} Our objective, formalized in Section 3.3, is to assign an advantage \texttt{A\_\allowbreak{}t} to each turn of every trajectory so that GRPO policy gradients distinguish contributions across turns. The objective entails the same three design constraints: (C1) \textbf{trajectory-level direction}: the trajectory\textquotesingle s overall quality relative to other samples from the same prompt, represented by \texttt{base}; (C2) \textbf{turn-level marginal contribution}: the improvement over the preceding turn, represented by \texttt{Δq/\allowbreak{}Δp}; and (C3) \textbf{scale comparability}: a common scale for raw Δ and base, provided by z-score normalization.

Sections 3.2 and 4.2 describe the reward structure and its components; here we specify the calculation.

\noindentparagraph*{Step 1: Obtain terminal trajectory scores.} For trajectory i in a GRPO group, i = 1,\ldots,ng, evaluate the final L2 snapshot of the entire trajectory, rather than an individual turn:

\[
\begin{aligned}
q^{(i)} = \mathrm{final\_quality}(\tau_i), \\
p^{(i)} = \mathrm{final\_penalty}(\tau_i)
\end{aligned}
\]

\noindentparagraph*{Step 2: Compute robust within-group z-scores separately for each axis.} Let \(e_i \in \{0,1\}\) indicate empty output, where \(e_i=1\) means trajectory i has an empty L2 output. Define the nonempty set \(\mathcal{K} = \{i : e_i = 0\}\) and \(n_{\mathrm{keep}} = |\mathcal{K}|\). Each axis is normalized independently:

\[
\begin{aligned}
\mu_x = \frac{1}{n_{\mathrm{keep}}} \sum_{i \in \mathcal{K}} x^{(i)}, \\
\sigma_x^2 = \frac{1}{n_{\mathrm{keep}}} \sum_{i \in \mathcal{K}} \left( x^{(i)} - \mu_x \right)^2, \\
x \in \{q, p\}
\end{aligned}
\]

\[
\begin{aligned}
z_q^{(i)} = \frac{q^{(i)} - \mu_q}{\sigma_q + \epsilon}, \\
z_p^{(i)} = \frac{p^{(i)} - \mu_p}{\sigma_p + \epsilon}, \\
\epsilon = 10^{-6}
\end{aligned}
\]

\noindentparagraph*{Meaning of robustness.} Empty outputs have floor quality scores and ceiling penalty scores, making them extreme outliers. Including them in the \(\mu/\sigma\) statistics compresses the z-scores of the remaining valid samples, allowing the same noise source to erase advantage differences between candidate trajectories. Empty outputs are therefore excluded from Step 2 and assigned values uniformly in Step 4.

\par\smallskip\noindent\textit{Step 3: Combine the axes.}\par\nobreak

\[
\mathrm{base}^{(i)} = z_q^{(i)} - z_p^{(i)}
\]

The construction is \(z(q) - z(p)\), not \(z(q - p)\). Each axis is normalized to unit variance before subtraction with equal weights, giving the quality and penalty components comparable contributions to the advantage, approximately 50\% each. This follows the principle of normalizing reward components separately before combining them, as in GDPO~\cite{liu2026gdpo} (Group reward-Decoupled normalization Policy Optimization) for multi-reward RL, which prevents reward signals from washing one another out through joint normalization. We specialize this principle to quality and penalty axes and extend it to turn-level credit.

\par\smallskip\noindent\textit{Step 4: Assign values to empty outputs.}\par\nobreak

\[
\mathrm{base}^{(i)} = \min_{j \in \mathcal{K}} \mathrm{base}^{(j)} - 0.5, \qquad \forall\, i \notin \mathcal{K}
\]

This ensures that empty outputs always rank worst within the group, while keeping their assigned magnitude bounded and preventing them from contaminating the statistics.

\noindentparagraph*{Step 5: Apply a group-level circuit breaker.} If the fraction of empty outputs exceeds \(\rho = 0.5\), that is, \(\frac{1}{n_g}\sum_i e_i > \rho\), set base to zero for the entire group. Groups with a majority of empty outputs are treated as groups with high noise from empty outputs and produce no gradient.

\par\smallskip\noindent\textit{Relation to the turn-level terms:}\par\nobreak

\[
\begin{gathered}
A_t = \underbrace{\mathrm{base}}_{\text{trajectory level: overall quality}} \\
{}+ \underbrace{\gamma_q\, z(\Delta q_t) - \gamma_p\, z(\Delta p_t)}_{\text{turn level: improvement over the preceding turn}}
\end{gathered}
\]

Base determines whether a trajectory should be favored, while Δ identifies which turns contribute most within it. Their sum yields complete turn-level credit assignment.

\noindentparagraph*{Object-level refinement through span credit.} Starting from \(A_t\), we further assign an object-level advantage to each L2 object k updated at turn t:

\[
A_{t,k} = A_t \cdot \big(1 + \gamma_o \cdot \mathrm{sign}(A_t) \cdot \hat{s}_k\big)
\]

Here, \(\hat{s}_k \in [0,1]\) is the quality score of object k, \textbf{driven by reward components evaluated at object-level granularity}: obj\_pen and obj\_bad perform per-object linting, bad\_evidence is assessed per evidence group, and obj\_bonus is based on the proportion of clean objects. Thus, \(A_{t,k}\) inherently carries object-level information. When \(A_t>0\), indicating a good turn, high-quality objects receive amplified credit and low-quality objects receive reduced credit. When \(A_t<0\), indicating a bad turn, low-quality objects receive stronger penalties, so good objects are not wrongly penalized and bad objects cannot receive undeserved credit.

\subsection*{4.4 RL Stage: Counterfactual Differencing}\label{sec:rl-stage-counterfactual-differencing}

Turn-level credit assignment through differencing can be traced to RUDDER\textquotesingle s return decomposition~\cite{arjona2019rudder}, which redistributes delayed rewards to individual time steps. We introduce same-input counterfactual evaluation to remove contamination from inherited memory, a challenge specific to our setting. Raw differencing, \texttt{Δq =\allowbreak{} q\_\allowbreak{}t − q\_\allowbreak{}\{t−1\}}, conflates two uncontrollable factors: \textbf{inherited memory quality}, accumulated in the previous L2 state rather than attributable to the current turn, and \textbf{noise from changing inputs}, because adjacent turns use different fact sets. Both are incorrectly attributed to the current turn, obscuring its true incremental contribution.

Counterfactual differencing, \texttt{Δq\_\allowbreak{}cf\_\allowbreak{}t =\allowbreak{} q\_\allowbreak{}turn{[}t{]} − q\_\allowbreak{}old\_\allowbreak{}at\_\allowbreak{}t}, re-evaluates the previous L2 state using \textbf{the same input as the current turn}. Subtracting this score from the updated state\textquotesingle s score retains only the current turn\textquotesingle s controllable contribution. This removes uncontrollable risk arising from inherited memory and changing inputs, so that rewards reflect only the current turn\textquotesingle s controllable effort.

Empirical evidence for RQ3 comes from a semantic check of the difference signal. The correlation between Δq and the number of current-turn update operations is \texttt{corr(\allowbreak{}Δq, ops) =\allowbreak{} −0.054}, effectively zero. On turns with \texttt{ops=\allowbreak{}0}, where L2 is unchanged, \texttt{\textbar{}Δq\textbar{} =\allowbreak{} 0.150}, or 84\% of the overall mean. Thus, even when L2 remains exactly the same, the apparent quality change is 0.15, demonstrating that raw differences predominantly reflect changes in the evaluation input rather than the value of the current update.

\noindentparagraph*{Consistent definition across experiments.} For channels whose L1 anchors change across turns, \texttt{Δq\_\allowbreak{}t} is defined by counterfactual differencing (\texttt{Δq\_\allowbreak{}t ≡ Δq\_\allowbreak{}cf\_\allowbreak{}t}). Fixed-anchor and purely L2-based components use ordinary first-order differences. The p axis also uses ordinary first-order differences.

\section*{5 Experiments}\label{sec:experiments}

\subsection*{5.1 Experimental Setup}\label{sec:experimental-setup}

\noindentparagraph*{Starting model.} We use the SFT-trained L2 memory construction model, Qwen3.5-4B~\cite{qwen2026qwen35}, initialized from the merged weights obtained after incremental SFT. All RL experiments optimize credit assignment on top of this model, rather than starting directly from pretraining.

\noindentparagraph*{Training.} We use GRPO with \texttt{lr=\allowbreak{}2e-6}, \texttt{num\_\allowbreak{}generations=\allowbreak{}8}, 8×H20 GPUs, and \texttt{max\_\allowbreak{}grad\_\allowbreak{}norm=\allowbreak{}1.0}. The only experimental variable is the credit-assignment mode, with five modes in total. The key grouping variable is task difficulty T, measured by the number of turns, T=3--9.

\par\noindent\textbf{Training data construction: stratified sampling and curriculum ordering.}\par\nobreak

\noindentparagraph*{Source:} an L1 fact dataset with manually annotated ground truth for 1,000 users.
\noindentparagraph*{Input sizes:} 300 facts for full-history construction, followed by 100 facts per incremental step.
\noindentparagraph*{Message construction:} a schema with abbreviated field names and fact references expressed as integer indices at the beginning of each line.
\noindentparagraph*{Index restoration:} the first turn establishes a complete mapping from integer indices to fact\_id values. During training, the integer indices in model outputs are restored to full \texttt{fact\_\allowbreak{}id} values.
\noindentparagraph*{Stratified sampling by turn count.} We select 294 trajectories from the 1,000 users using the following sampling rates within turn-count strata: T=3, 10\%; T=4, 15\%; T=5--6, 30\%; T=7--8, 45\%; and T=9--20, 100\%. Users with T\textgreater20 are discarded. Behavior-value strata exhibit a heavy-tailed distribution. For a representative user with 412 facts, M1=233, M2=107, M3=69, and \textbf{M4=3}. High-value conversion behaviors are extremely rare, motivating the high weight of 0.30 assigned to key-information retention components such as key\_ret\_po.
\noindentparagraph*{Curriculum ordering.} We sort by \texttt{(\allowbreak{}number of turns, number of facts)} in ascending order, placing shorter trajectories before longer ones. Turn-based difficulty therefore increases with training step, producing an easy-to-hard curriculum. After rollout, the step ranges by turn count are \texttt{T=\allowbreak{}3@0–7, T=\allowbreak{}4@8–19, T=\allowbreak{}5@20–47, T=\allowbreak{}6@48–74, T=\allowbreak{}7@75–101, T=\allowbreak{}8@102–128, T=\allowbreak{}9@129+}.
\noindentparagraph*{Length distribution:} 300 facts for the full-history turn and 100 facts per incremental turn. Within each turn-count stratum, secondary sorting by fact count reduces variation in turn count and input length within a training step.

\subsection*{5.2 Ablation Design: Five Credit-Assignment Modes}\label{sec:ablation-design-five-credit-assignment-modes}

The only experimental variable is the credit-assignment mode. Turn-level Δ uses counterfactual differencing, consistent with Section 4.4: \texttt{Δq\_\allowbreak{}t ≡ Δq\_\allowbreak{}cf\_\allowbreak{}t =\allowbreak{} q\_\allowbreak{}turn{[}t{]} − q\_\allowbreak{}old\_\allowbreak{}at\_\allowbreak{}t} for t≥1, re-evaluating the previous L2 state under the current input. For turn 0, \texttt{Δq\_\allowbreak{}0 =\allowbreak{} q\_\allowbreak{}0}, the absolute increment from an empty starting state. The five modes are compared below.

The first four form a \textbf{progressive ablation of KuaFu-Credit}: exp3 is the full method, exp1 and exp2 remove its components, and exp4 adds the \(\gamma_p\) curriculum.

\begin{table*}[htbp]
\caption{Five credit-assignment modes and their ablation roles.}\label{tab:credit-modes}
\centering
\small
\setlength{\tabcolsep}{3pt}
\renewcommand{\arraystretch}{1.18}
\begin{tabular}{@{}L{0.10000\dimexpr\textwidth-8\tabcolsep\relax}L{0.12000\dimexpr\textwidth-8\tabcolsep\relax}L{0.37000\dimexpr\textwidth-8\tabcolsep\relax}L{0.34000\dimexpr\textwidth-8\tabcolsep\relax}L{0.07000\dimexpr\textwidth-8\tabcolsep\relax}@{}}
\toprule
Experiment & Mode & Ablation role & Formula & RQ \\
\midrule
exp1 & no\_diff & Standard GRPO baseline, equivalent to KuaFu-Credit without turn-level differencing & \texttt{A\_\allowbreak{}t =\allowbreak{} base} & RQ1 \\
exp2 & single\_axis & \textbf{KuaFu-Credit without axis separation}, using a single combined difference & \texttt{A\_\allowbreak{}t =\allowbreak{} base + γ·Δr\_\allowbreak{}t} & RQ2 \\
exp3 & dual\_axis & \textbf{KuaFu-Credit}, the full method & \texttt{A\_\allowbreak{}t =\allowbreak{} base + γ\_\allowbreak{}q·z(\allowbreak{}Δq\_\allowbreak{}t) − γ\_\allowbreak{}p·z(\allowbreak{}Δp\_\allowbreak{}t)} & RQ2 \\
exp4 & curriculum & \textbf{KuaFu-Credit + Cur}, the \(\gamma_p\) curriculum variant & Same as exp3, but \(\gamma_p\) is scheduled over training steps & RQ4 \\
exp5 & proxmo & External state-of-the-art comparison, not an ablation & \texttt{Ã\^{}E + ω·A\^{}S\_\allowbreak{}t} & --- \\
\bottomrule
\end{tabular}
\end{table*}

For brevity, we refer to exp4 as \textbf{KuaFu-Credit+Cur}, or \textbf{+Cur}, and to exp1 and exp2 as GRPO (w/o Diff) and w/o Axis, respectively. Exp1 is the standard GRPO baseline, broadcasting trajectory-level advantages without turn-level credit assignment, and is the direct comparison for KuaFu-Credit on the main task.

\noindentparagraph*{Implementation details.} Before composition, turn-level differences undergo \textbf{within-group z-score normalization across samples at the same turn} to match the scale of base. If the within-group standard deviation is at or below the floor of 0.05, all differences for that turn are set to zero to prevent a nearly constant axis from amplifying noise.

\par\noindent
ProxMO~\cite{fang2026proxmo} is summarized in Section 2.2. Its reproduction uses the original hyperparameters: α=4.0, β=0.1, τ=0.1, γ=0.95, and ω=1.0.
\par

\subsection*{5.3 Evaluation Metrics}\label{sec:evaluation-metrics}

We use two evaluation protocols, corresponding to the training-process and outcome metrics in Section 5.4:

\par\noindent\textbf{Training-process metrics.}\par\nobreak
\noindentparagraph*{Training health:} \texttt{loss}, \texttt{kl}, \texttt{entropy}, \texttt{grad\_\allowbreak{}norm}, \texttt{reward/\allowbreak{}pass\_\allowbreak{}at\_\allowbreak{}k\_\allowbreak{}max}, and \texttt{reward/\allowbreak{}empty\_\allowbreak{}l2\_\allowbreak{}ratio}.
\noindentparagraph*{Turn-level quality readings:} q-axis components \texttt{attr\_\allowbreak{}c1}, \texttt{key\_\allowbreak{}ret\_\allowbreak{}po}, \texttt{abstractness}, and \texttt{obj\_\allowbreak{}bonus}; p-axis components \texttt{obj\_\allowbreak{}pen}, \texttt{dimfit\_\allowbreak{}pen}, \texttt{dedup\_\allowbreak{}pen}, \texttt{hallu\_\allowbreak{}mid\_\allowbreak{}ratio}, and \texttt{n\_\allowbreak{}bad\_\allowbreak{}kind}.

\noindentparagraph*{Downstream task metrics:} a benchmark covering key-information retention, object quality, structural compliance, and related categories. Ground-truth anchors are manually annotated, and Qwen3.8-27B serves as the judge (Section 5.4.2).

\noindentparagraph*{Key grouping variable:} task difficulty T, measured in turns. All conclusions are reported separately for T=3--9.

\noindentparagraph*{Interpretation constraint.} Starting at T=7, the total reward \texttt{r} becomes misleading: gains can arise from suppressing \texttt{p\_\allowbreak{}turn} rather than genuinely retaining information. Conclusions must therefore be grounded in key quality metrics such as \texttt{key\_\allowbreak{}ret}, \texttt{cov\_\allowbreak{}key}, and \texttt{q\_\allowbreak{}turn}.
\par

\subsection*{5.4 Main Results: Training-Process and Outcome Metrics}\label{sec:main-results-training-process-and-outcome-metrics}

We report two sets of results: \textbf{Section 5.4.1, training-process metrics}, including reward, quality, violations, and difficulty-specific performance, with two ranking tables and Figure 5; and \textbf{Section 5.4.2, outcome metrics}, evaluating downstream incremental task performance after training.

\papersectionthree{5.4.1 Training-Process Metrics}\label{sec:training-process-metrics}

\noindentparagraph*{Overall rankings across all 139 training steps.} Of the six core metrics, KuaFu-Credit ranks first on r, q\_turn, key\_ret\_po, cov\_key, and p\_turn, where lower is better. It ranks third only on semantic consistency, attr\_c1, trailing the best by 0.004.

\begin{table*}[htbp]
\caption{Overall metric rankings across all 139 training steps.}\label{tab:overall-rankings}
\centering
\small
\setlength{\tabcolsep}{3pt}
\renewcommand{\arraystretch}{1.18}
\begin{tabular}{@{}L{0.10000\dimexpr\textwidth-2\tabcolsep\relax}L{0.90000\dimexpr\textwidth-2\tabcolsep\relax}@{}}
\toprule
Metric & Ranking (best to worst) \\
\midrule
\texttt{r} & KuaFu-Credit (0.534) \textgreater{} +Cur (0.509) \textgreater{} w/o Axis (0.503) \textgreater{} ProxMO (0.498) \textgreater{} w/o Diff (0.463) \\
\texttt{q\_\allowbreak{}turn} & KuaFu-Credit (0.738) \textgreater{} +Cur (0.727) \textgreater{} w/o Axis (0.720) \textgreater{} ProxMO (0.717) \textgreater{} w/o Diff (0.703) \\
\texttt{key\_\allowbreak{}ret\_\allowbreak{}po} & KuaFu-Credit (0.204) \textgreater{} +Cur (0.200) \textgreater{} ProxMO (0.163) \textgreater{} w/o Axis (0.156) \textgreater{} w/o Diff (0.154) \\
\texttt{cov\_\allowbreak{}key} & KuaFu-Credit (0.203) \textgreater{} +Cur (0.199) \textgreater{} ProxMO (0.162) \textgreater{} w/o Axis (0.156) \textgreater{} w/o Diff (0.154) \\
\texttt{attr\_\allowbreak{}c1} & w/o Axis (0.608) \textgreater{} ProxMO (0.605) \textgreater{} KuaFu-Credit (0.604) \textgreater{} +Cur (0.598) \textgreater{} w/o Diff (0.594) \\
\texttt{p\_\allowbreak{}turn}↓ & KuaFu-Credit (0.043) \textless{} +Cur (0.056) \textless{} w/o Axis (0.057) \textless{} ProxMO (0.059) \textless{} w/o Diff (0.078) \\
\bottomrule
\end{tabular}
\end{table*}

\noindentparagraph*{Note.} \texttt{cov\_\allowbreak{}key} is the unweighted coverage of key facts. \texttt{key\_\allowbreak{}ret\_\allowbreak{}po} further weights facts by behavior-value strata and normalizes by object count to resist count inflation. Their similar values and identical rankings provide a mutual robustness check.

Overall means, however, conceal the difficulty structure. The central finding is how the leading method changes across turn-count strata:

\begin{table*}[htbp]
\caption{Best-performing methods by turn-count stratum.}\label{tab:difficulty-rankings}
\centering
\small
\setlength{\tabcolsep}{3pt}
\renewcommand{\arraystretch}{1.18}
\begin{tabular}{@{}L{0.10000\dimexpr\textwidth-6\tabcolsep\relax}L{0.29000\dimexpr\textwidth-6\tabcolsep\relax}L{0.32000\dimexpr\textwidth-6\tabcolsep\relax}L{0.29000\dimexpr\textwidth-6\tabcolsep\relax}@{}}
\toprule
Stratum & Best r & Best key\_ret & Best q\_turn \\
\midrule
T=3 & w/o Diff (0.509) & ProxMO (0.209) & w/o Diff (0.715) \\
T=4 & \textbf{+Cur} (0.509) & \textbf{+Cur} (0.250) & +Cur (0.734) \\
T=5 & \textbf{KuaFu-Credit} (0.553) & \textbf{KuaFu-Credit} (0.220) & KuaFu-Credit (0.750) \\
T=6 & \textbf{KuaFu-Credit} (0.533) & \textbf{KuaFu-Credit} (0.201) & KuaFu-Credit (0.736) \\
T=7 & \textbf{KuaFu-Credit} (0.543) & \textbf{KuaFu-Credit} (0.209) & KuaFu-Credit (0.739) \\
T=8 & \textbf{+Cur} (0.555) & \textbf{+Cur} (0.198) & KuaFu-Credit (0.735) \\
T=9 & \textbf{+Cur} (0.587) & \textbf{+Cur} (0.234) & \textbf{+Cur} (0.751) \\
\bottomrule
\end{tabular}
\end{table*}

\begin{figure*}[htbp]
\centering
\includegraphics[width=\textwidth]{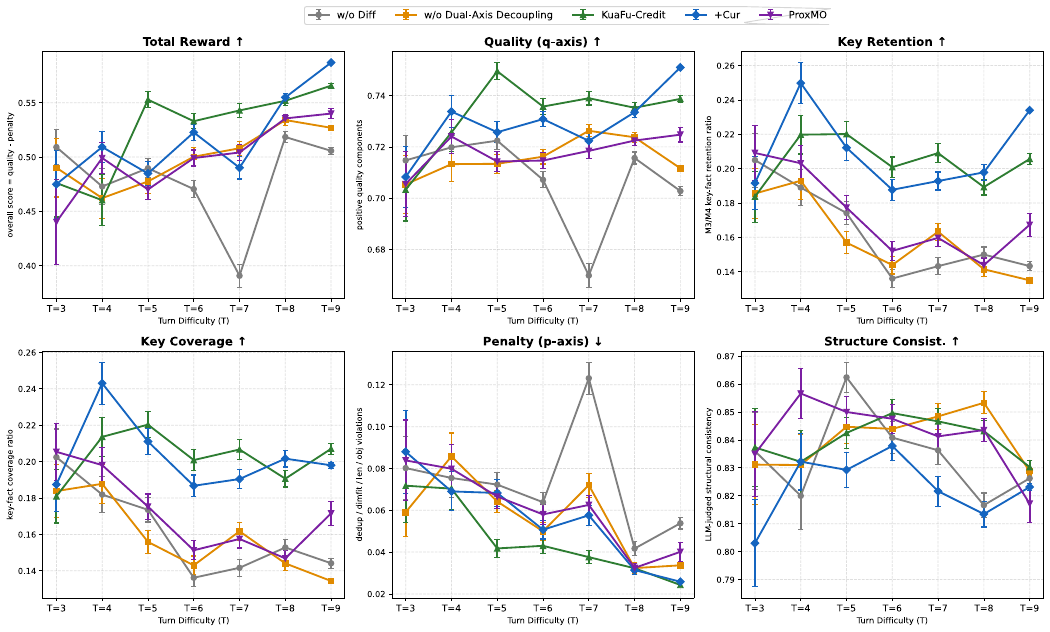}
\caption{\textbf{Figure 5: Main ablation results across five mechanisms, task difficulty, and six metrics.} The five curves correspond to GRPO, w/o Axis, KuaFu-Credit, +Cur, and ProxMO. The horizontal axis groups tasks by turn-count difficulty. The six panels show total reward r, quality channel q\_turn, key-information retention key\_ret\_po, coverage cov\_key, penalty channel p\_turn, and structural consistency struct. Here, r = q\_turn − p\_turn; q\_turn is the weighted sum of quality components, attr\_c1, abstractness, key\_ret\_po, and obj\_bonus; key\_ret\_po is the weighted proportion of cited key facts among all key facts; cov\_key is key-fact coverage; p\_turn is the sum of obj\_pen, dimfit\_pen, dedup\_pen, halluc\_pen, and len\_pen, with lower values preferred; and struct is LLM-judged structural consistency. Curves show means within each difficulty bucket, and error bars show standard errors of the mean.}
\Description{Main ablation results}
\label{fig:5}
\end{figure*}

The difficulty-specific trends in Figure 5 can be interpreted in relation to the \(\gamma_p\) curriculum:

\noindentparagraph*{+Cur: early suppression followed by a late rebound.} Exp4 starts with a low \(\gamma_p\), approximately 0.27 during construction, giving penalties a weak weight. This encourages more memory creation and exploration. At T=5--7, its short-term \texttt{q\_\allowbreak{}turn} and \texttt{key\_\allowbreak{}ret} are below those of KuaFu-Credit with \(\gamma_p\) fixed at its full value. As training progresses, \(\gamma_p\) approaches 1.0, reaching it around step 130. Once the penalty signal is restored, \texttt{r}, \texttt{q\_\allowbreak{}turn}, and \texttt{key\_\allowbreak{}ret} overtake the full method at T=8--9. This empirically supports the curriculum hypothesis that restoring the penalty axis is more valuable on longer tasks.
\noindentparagraph*{KuaFu-Credit: stable performance but limited late-stage gains.} Exp3 fixes \(\gamma_p\) at 1.0. It ranks first at all three moderate difficulty levels, T=5--7, and strengthens as difficulty increases, but +Cur overtakes it on long tasks, T=8--9. Fixed strong penalties provide no early exploration window, and turn-level noise accumulates on very long trajectories.
\noindentparagraph*{w/o Diff: sharp degradation as difficulty increases.} Without turn-level attribution, exp1 still ranks first on r at T=3. From T=7 onward, however, r collapses to 0.391, \texttt{p\_\allowbreak{}turn} rises roughly threefold, and \texttt{key\_\allowbreak{}ret} remains among the worst. This illustrates degeneration without credit assignment.

\papersectionthree{5.4.2 Outcome Metrics: Downstream Task Evaluation}\label{sec:outcome-metrics-downstream-task-evaluation}

\noindentparagraph*{Validation data and scoring protocol.} We use an internally constructed benchmark with 50 users and 10 ground-truth anchors per user: manually annotated gold facts that L2 must cover. The evaluation configuration contains 12 checks with weights totaling 96; w\_score is normalized against this maximum of 96. Qwen3.8-27B is the judge, with temperature 0. The \textbf{downstream incremental evaluation} scores the pipeline end to end: full-history construction from 300 raw behaviors, followed by seven incremental turns of 100 behaviors each. We refer to this protocol below as incremental evaluation. The reported metric is the weighted overall score \texttt{w\_\allowbreak{}score}, computed as the sum of weighted check scores and normalized against the maximum of 96.

\noindentparagraph*{Control model.} The SFT-trained L2 memory construction model, without RL, scores 0.7880 in incremental evaluation. This is the starting model described in Section 5.1.

\begin{table*}[htbp]
\caption{Best incremental evaluation scores across the five experiments.}\label{tab:incremental-scores}
\centering
\small
\setlength{\tabcolsep}{3pt}
\renewcommand{\arraystretch}{1.18}
\begin{tabular}{@{}L{0.11000\dimexpr\textwidth-6\tabcolsep\relax}L{0.41000\dimexpr\textwidth-6\tabcolsep\relax}L{0.25000\dimexpr\textwidth-6\tabcolsep\relax}L{0.23000\dimexpr\textwidth-6\tabcolsep\relax}@{}}
\toprule
Experiment & Mode & Best incremental evaluation score & Difference from SFT base (pp) \\
\midrule
exp4 & gamma\_curriculum, γ curriculum & 0.8180 & +3.0 \\
exp3 & dual\_axis, separate q+p axes & 0.8060 & +1.8 \\
exp5 & proxmo & 0.8000 & +1.2 \\
exp1 & no\_diff & 0.7951 & +0.7 \\
exp2 & single\_axis & 0.7810 & −0.7 \\
\bottomrule
\end{tabular}
\end{table*}

The \textbf{downstream evaluation checks} are independent of the training reward components in Section 4.2.2.

\papersectionthree{5.4.3 Main Finding}\label{sec:main-finding}
The value of a credit-assignment mechanism depends strongly on task difficulty.

\noindentparagraph*{Moderate difficulty, T=5--7, favors the full method with fixed \(\gamma_p\).} KuaFu-Credit ranks first on r, key\_ret, and q\_turn across all three strata. It is also the only mode that strengthens with difficulty, with r increasing from 0.476 at T=3 to 0.543 at T=7.
\noindentparagraph*{Long tasks, T=8--9, require the curriculum variant.} +Cur overtakes the full method from T=8 and leads substantially at T=9, ranking first on r (0.587), key\_ret (0.234), and q\_turn (0.751).
\noindentparagraph*{GRPO and w/o Axis are unsuitable for long trajectories.} GRPO degrades sharply as difficulty increases, ranking last at T=7 with 0.391. The w/o Axis variant has the fewest violations and best semantics but the weakest key-information retention, ranking last at T=8 with key\_ret of 0.143.
\noindentparagraph*{ProxMO ranks in the middle.} It has the best struct score overall (0.848), but key-information retention drops to 0.146 at T=8.

\subsection*{5.5 Mechanistic Evidence: Sign Agreement and the Value of Dual Axes}\label{sec:mechanistic-evidence-sign-agreement-and-the-value-of-dual-axes}

We now move from outcomes to mechanisms, evaluating credit-assignment quality at two levels:

\noindentparagraph*{Mechanistic metrics:} advantage spread, \texttt{spread}, defined as the mean within-trajectory range of turn-level advantages, max−min; mean advantage, which should be approximately zero for a clean signal; and \textbf{sign agreement (SA)}, a credit-assignment health metric measuring whether the assigned advantage direction matches the direction of actual improvement at each turn:

\[
\begin{gathered}
\mathrm{SA} = \frac{1}{|\mathcal{T}|}\sum_{\tau\in\mathcal{T}}\frac{1}{T_\tau}\\
\quad \sum_{t=1}^{T_\tau}\mathbb{1}\big[\mathrm{sign}(A_t) = \mathrm{sign}(\Delta q_t - \Delta p_t)\big]
\end{gathered}
\]

The reference direction uses unnormalized \texttt{Δq−Δp}, a fixed, method-independent yardstick. All five experiments are truncated and aligned at the same step and T, yielding 854 turn-level observations. SA supports comparisons across modes and monitoring within training; it is not claimed to represent absolute ground truth.
\noindentparagraph*{Effectiveness metrics:} differences in turn-level quality readings across the five mechanisms, covering the q- and p-axis components of the training-process metrics in Section 5.3.

\noindentparagraph*{Which mechanism assigns the correct direction? Overall sign agreement.} SA on the same 854 turn-level observations is:

\begin{table}[htbp]
\caption{Overall sign agreement on 854 aligned turn-level observations.}\label{tab:sign-agreement}
\centering
\small
\setlength{\tabcolsep}{3pt}
\renewcommand{\arraystretch}{1.18}
\begin{tabular}{@{}L{0.49000\dimexpr\columnwidth-4\tabcolsep\relax}L{0.15000\dimexpr\columnwidth-4\tabcolsep\relax}L{0.36000\dimexpr\columnwidth-4\tabcolsep\relax}@{}}
\toprule
Mechanism & SA & Turns with direction mismatch \\
\midrule
GRPO (w/o Diff) & 45.1\% & 469/854 \\
w/o Axis & 90.1\% & 85/854 \\
\textbf{KuaFu-Credit} & \textbf{99.4\%} & \textbf{5/854} \\
KuaFu-Credit+Cur & 96.4\% & 31/854 \\
ProxMO & 96.0\% & 34/854 \\
\bottomrule
\end{tabular}
\end{table}

\begin{figure*}[htbp]
\centering
\includegraphics[width=\textwidth]{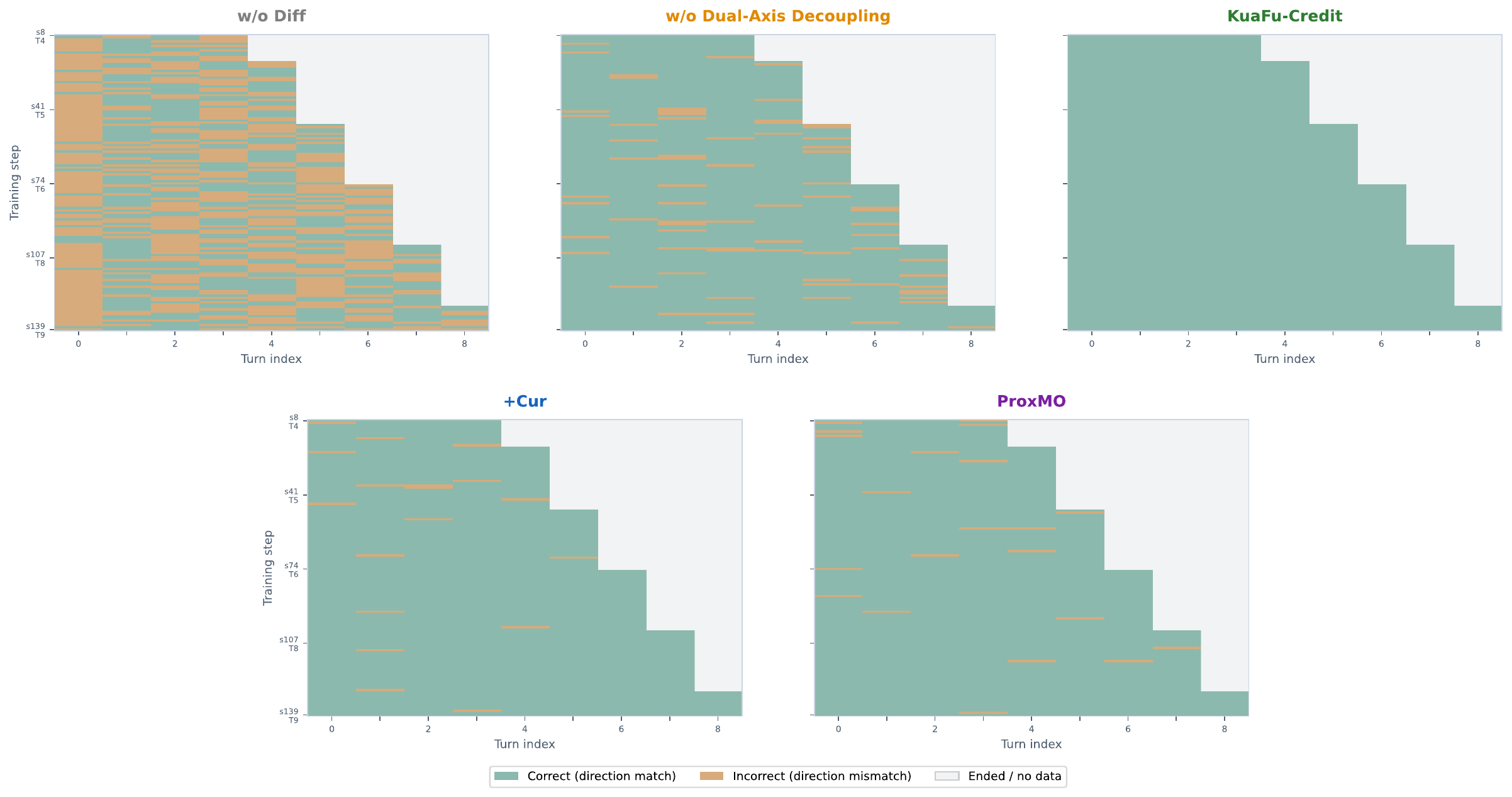}
\caption{\textbf{Figure 6: Sign-agreement heatmaps for five mechanisms.} The top row shows w/o Diff, w/o Axis, and KuaFu-Credit; the bottom row shows +Cur and ProxMO, with the two bottom-row panels centered as a group. Each row within a heatmap represents one training-step trajectory, sorted by step, and each column represents a turn; index 0 is the initial full-history construction. All five experiments are truncated to the final step of the shortest run, ProxMO, with step ≤ 139. The figure retains 132 aligned trajectories from steps 8--139, spanning T=4--9 and 854 valid turn-level observations. All five panels share the same step/T arrangement, allowing cell-by-cell comparison.}
\Description{Sign-agreement heatmaps}
\label{fig:6}
\end{figure*}

The reference improvement direction is \texttt{truth\_\allowbreak{}t =\allowbreak{} Δq\_\allowbreak{}t − Δp\_\allowbreak{}t}, where \texttt{Δq\_\allowbreak{}t} is the quality change and \texttt{Δp\_\allowbreak{}t} is the penalty change, with positive values indicating worsening penalties. Pale teal indicates agreement between the advantage and reference-improvement directions, muted warm orange indicates disagreement, and light gray marks ended trajectories or missing data, excluded from valid-observation statistics. Experiment-title colors match Figures 5 and 8. Heatmap colors encode direction agreement only, not experiment identity or advantage magnitude. The cells retain the original figure\textquotesingle s binary positive/nonpositive criterion; overall SA and mismatch counts follow the table in this section. GRPO has large muted-orange regions, whereas KuaFu-Credit is predominantly pale teal.

GRPO\textquotesingle s 45.1\% is approximately chance level. With A identically zero, the criterion reduces to the fraction of turns whose true direction is positive, quantifying the absence of turn-level allocation. KuaFu-Credit misassigns the direction on only five turns.

\noindentparagraph*{Measurement convention.} In this SA table, A is the \textbf{turn-level difference direction} produced by each mechanism before z-score normalization. Base is a trajectory-level constant and is set to zero because it does not affect the turn-level sign comparison. Thus, SA evaluates the directional correctness of dual-axis differencing. The slightly lower SA of +Cur, 96.4\%, reflects the deliberate trade-off from \textbf{\(\gamma_p<1\)}: when \textbar Δq\textbar{} and \textbar Δp\textbar{} have similar magnitudes and opposite signs, the scaled penalty contribution is insufficient to offset declining quality, causing a small number of boundary cases to flip sign, approximately 1.5\%. This is not a defect but the intended cost of weakening penalties early in training. The gap disappears once \(\gamma_p\) reaches its full value, as shown in the training-dynamics analysis below.
\par

\noindentparagraph*{Intuition for decoupling: raw combination versus axis-wise z-scores, RQ2.} The two left panels of Figure 7 show the input signals, the turn-level variations in Δq and Δp. They use independent color scales: σ(Δq)=0.30 is 2.5 times σ(Δp)=0.12, and a shared scale would misleadingly suggest that the penalty axis has no variation. The two right panels show the alternative combinations. Raw combination \textbf{completely washes out the structure of the penalty axis}, leaving an almost white panel, whereas axis-wise z-score normalization \textbf{restores the penalty signal}.

\begin{figure*}[htbp]
\centering
\includegraphics[width=\textwidth]{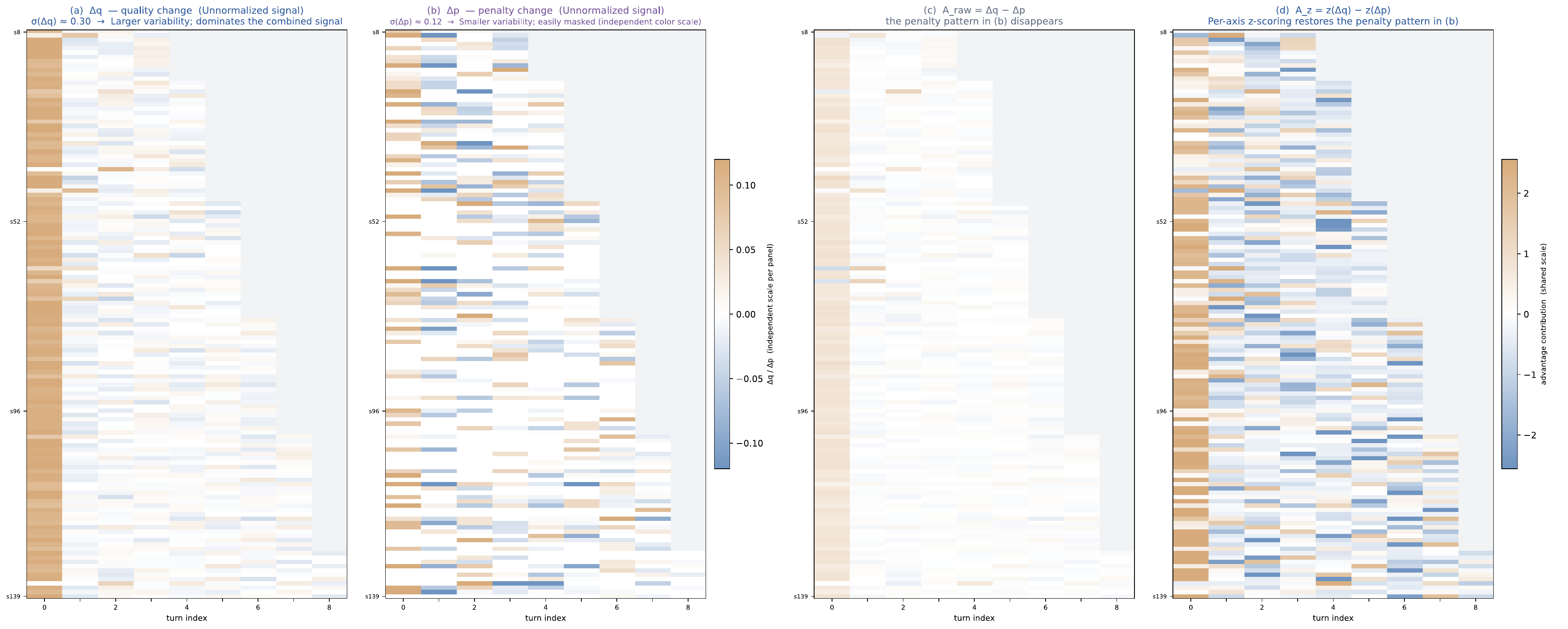}
\caption{\textbf{Figure 7: Turn-level comparison of raw combination and axis-wise z-score normalization.} We use 132 trajectories with step ≤ 139 and T=4--9. Each row represents a trajectory, and each column a turn. Four panels are arranged horizontally. Panels (a) and (b) show the input signals Δq and Δp with independent color scales, exposing their respective variation: σ(Δq)≈0.30 and σ(Δp)≈0.12, so the quality axis varies roughly 2.5 times as much as the penalty axis. Panels (c) and (d) show raw composition, \texttt{Δq−Δp}, and axis-wise normalized composition, \texttt{z(\allowbreak{}Δq)−z(\allowbreak{}Δp)}, on a shared color scale for direct comparison. In the raw composition, the penalty structure visible in (b) is obscured in (c), which is almost white; axis-wise normalization restores this structure in (d). All four color scales are centered at zero: blue indicates negative values, white zero, warm orange positive values, and light gray ended trajectories or missing data. Colors encode numerical direction and magnitude, not correctness of credit assignment.}
\Description{Raw combination versus axis-wise z-score normalization}
\label{fig:7}
\end{figure*}

A single-trajectory case study provides a concrete example. At one turn, \texttt{Δp =\allowbreak{} +0.06}, indicating worsening structural quality that should incur a penalty; raw composition gives \texttt{+0.089}, still assigning positive credit, whereas axis-wise normalization gives \texttt{−0.824}, correctly penalizing it. Raw composition is positive for every such turn in this comparison, while normalization flips all of them to negative.

\noindentparagraph*{Training dynamics: online evidence for curriculum scheduling.} Figure 8 traces SA over training steps using a 15-step sliding window. KuaFu-Credit starts near 1.0 and remains there, indicating that directional correctness from dual-axis separation does not depend on training progress. +Cur rises steadily from approximately 0.94 to 0.99, with \textbf{the upward inflection occurring just after \(\gamma_p\) crosses 0.5}. This directly shows online that the curriculum schedule progressively improves directional accuracy. GRPO remains near 0.5 throughout.

\begin{figure*}[htbp]
\centering
\includegraphics[width=\textwidth]{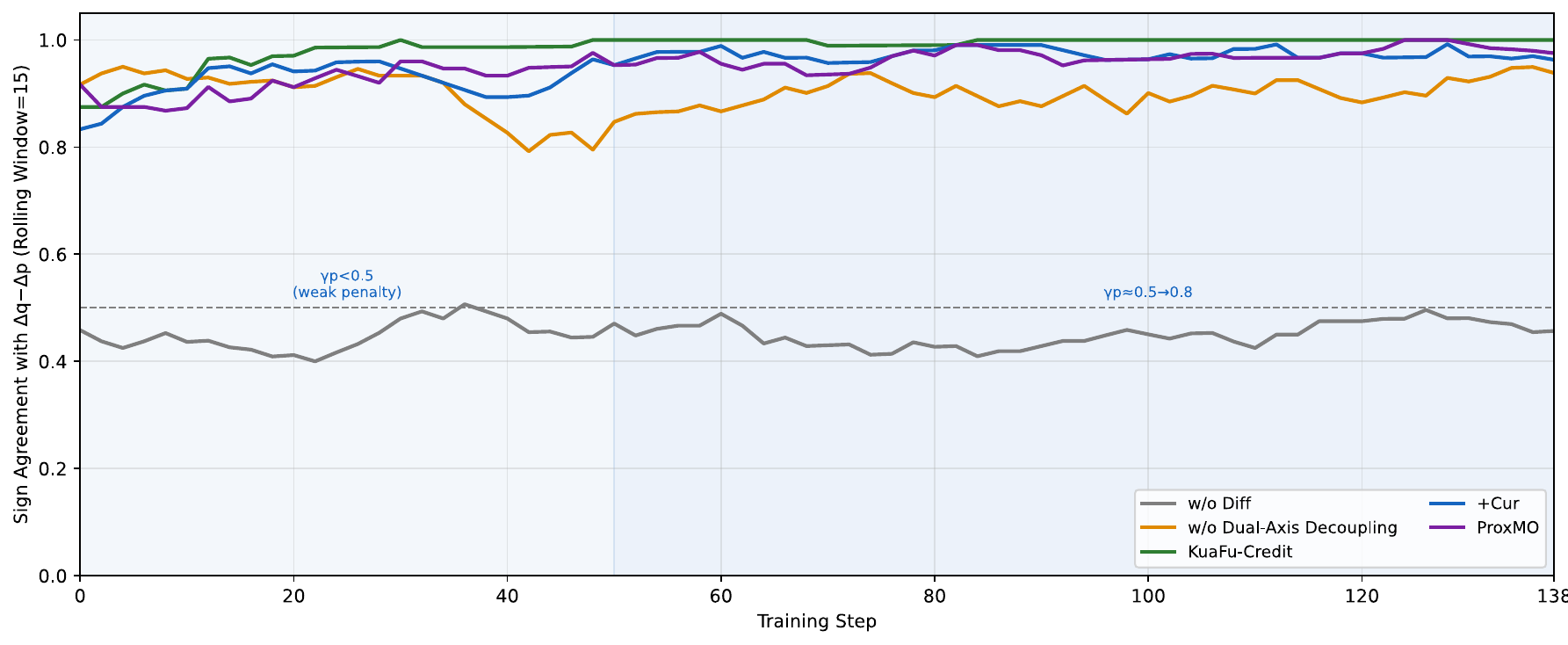}
\caption{\textbf{Figure 8: Sign agreement over training, using a 15-step sliding window.} All five experiments are truncated to step ≤ 139. The vertical axis measures sign agreement between the advantage direction and Δq−Δp. We evaluate a 15-step window every two steps and show only windows containing at least 20 valid turn-level observations. The dashed gray line marks 0.5. Blue background shading and interval labels indicate the gradual increase in +Cur\textquotesingle s penalty weight \(\gamma_p\). KuaFu-Credit remains near 1.0 from the beginning of training, while +Cur increases from approximately 0.94 to 0.99, with its inflection occurring just after \(\gamma_p\) crosses 0.5. This is direct online evidence of progressively improving directional accuracy under curriculum scheduling. GRPO remains near 0.5 throughout.}
\Description{Evolution of sign agreement during training}
\label{fig:8}
\end{figure*}

\noindentparagraph*{Data scope.} The training pool contains 294 stratified trajectories. The saved dataset used for mechanistic analysis contains one trajectory per step, rather than all eight generations, yielding 139 trajectories in total. After truncating all five experiments to step ≤ 139, their common subset contains 132 trajectories aligned by step and T, averaging approximately 6.5 turns per trajectory and totaling 854 turn-level observations. Panels can therefore be compared cell by cell. Global statistics approximate the z-score normalization for the directional illustration.
\par

\subsection*{5.6 Generalization to WebShop: Success Rate and Continuous Score}\label{sec:generalization-to-webshop-success-rate-and-continuous-score}

To further evaluate cross-domain generalization, we compare KuaFu-Credit with multi-turn agent RL methods including GiGPO~\cite{feng2025gigpo}, the current state of the art, GRPO~\cite{shao2024deepseekmath}, and ProxMO~\cite{fang2026proxmo} on WebShop~\cite{yao2022webshop} under strictly matched settings. The protocol is identical at both model scales: all methods share the same base model and common hyperparameters and are trained for 400 steps; \textbf{the credit-assignment algorithm is the only variable}. We report two metrics: \textbf{validation success rate (sr)}, the hard success metric defined as the fraction of tasks with \texttt{win=\allowbreak{}+10}, and \textbf{continuous task score (score)}, the soft metric reported as task\_score.

\papersectionthree{5.6.1 Qwen2.5-1.5B}\label{sec:webshop-1p5b}

\begin{figure*}[htbp]
\centering
\includegraphics[width=\textwidth]{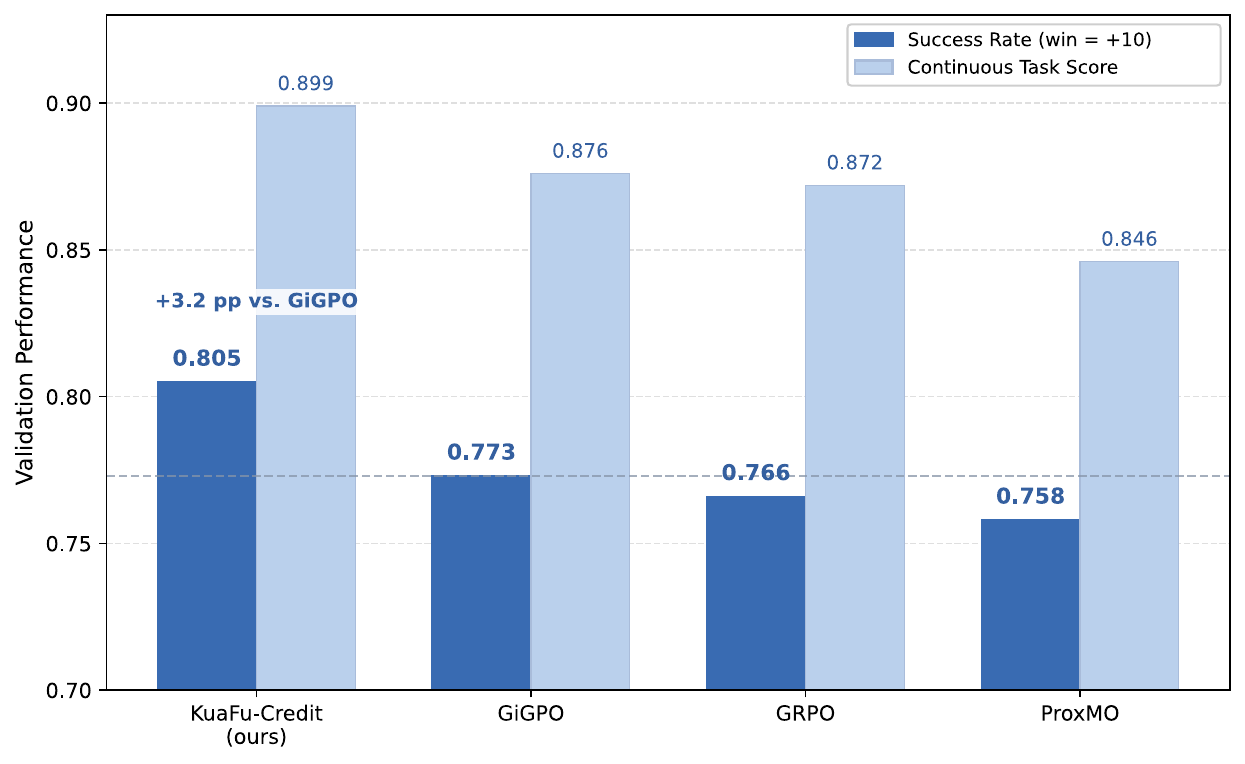}
\caption{\textbf{Figure 9: Generalization to WebShop with Qwen2.5-1.5B.} In each group, the left dark-blue bar shows sr, the hard success metric defined as the validation success rate, or the fraction with \texttt{win=\allowbreak{}+10}, and the right light-blue bar shows score, the continuous task\_score. All four algorithms share the base model and common hyperparameters, including \texttt{use\_\allowbreak{}small=\allowbreak{}True} and 400 training steps; the only variable is the credit-assignment algorithm. KuaFu-Credit leads on both metrics, with sr 0.805 and score 0.899, improving success rate over the state-of-the-art GiGPO baseline by 3.2 percentage points. The dashed gray-blue line marks GiGPO\textquotesingle s sr.}
\Description{WebShop comparison with Qwen2.5-1.5B}
\label{fig:9}
\end{figure*}

\begin{table}[htbp]
\caption{WebShop results with Qwen2.5-1.5B.}\label{tab:webshop-1p5b}
\centering
\small
\setlength{\tabcolsep}{3pt}
\renewcommand{\arraystretch}{1.18}
\begin{tabular}{@{}L{0.40000\dimexpr\columnwidth-4\tabcolsep\relax}L{0.31000\dimexpr\columnwidth-4\tabcolsep\relax}L{0.29000\dimexpr\columnwidth-4\tabcolsep\relax}@{}}
\toprule
Algorithm & Validation success rate (sr) & Continuous task score \\
\midrule
\textbf{KuaFu-Credit (ours)} & \textbf{0.805} & \textbf{0.899} \\
GiGPO, SOTA & 0.773 & 0.876 \\
GRPO & 0.766 & 0.872 \\
ProxMO & 0.758 & 0.846 \\
\bottomrule
\end{tabular}
\end{table}

\noindentparagraph*{KuaFu-Credit leads on both metrics.} It achieves sr 0.805 and score 0.899, improving success rate over GiGPO by \textbf{3.2 percentage points}, from 0.773 to 0.805, while also leading on the continuous score by 2.3 percentage points. The improvement is not confined to one metric: the hard and soft metrics agree, ruling out the possibility of an inflated soft metric.
\noindentparagraph*{The ranking is consistent with the main experiments.} KuaFu-Credit \textgreater{} GiGPO \textgreater{} GRPO \textgreater{} ProxMO corroborates KuaFu-Credit\textquotesingle s advantage over the single-axis and no-differencing ablations in Section 5.4. This indicates that the benefits of separate quality and penalty accounting transfer from user memory construction to e-commerce decision-making, including at the smaller 1.5B model scale.
\noindentparagraph*{The baselines are sufficiently strong.} GiGPO is a recognized state-of-the-art method for long-horizon credit assignment. Its sr of 0.773 is substantially above those of plain GRPO, 0.766, and ProxMO, 0.758. KuaFu-Credit\textquotesingle s further gain of 3.2 percentage points over this strong baseline indicates that the improvement comes from the credit-assignment structure itself---q/p separation and turn-level differencing---rather than a weak baseline.

\papersectionthree{5.6.2 Qwen2.5-7B}\label{sec:webshop-7b}

\begin{figure*}[htbp]
\centering
\includegraphics[width=\textwidth]{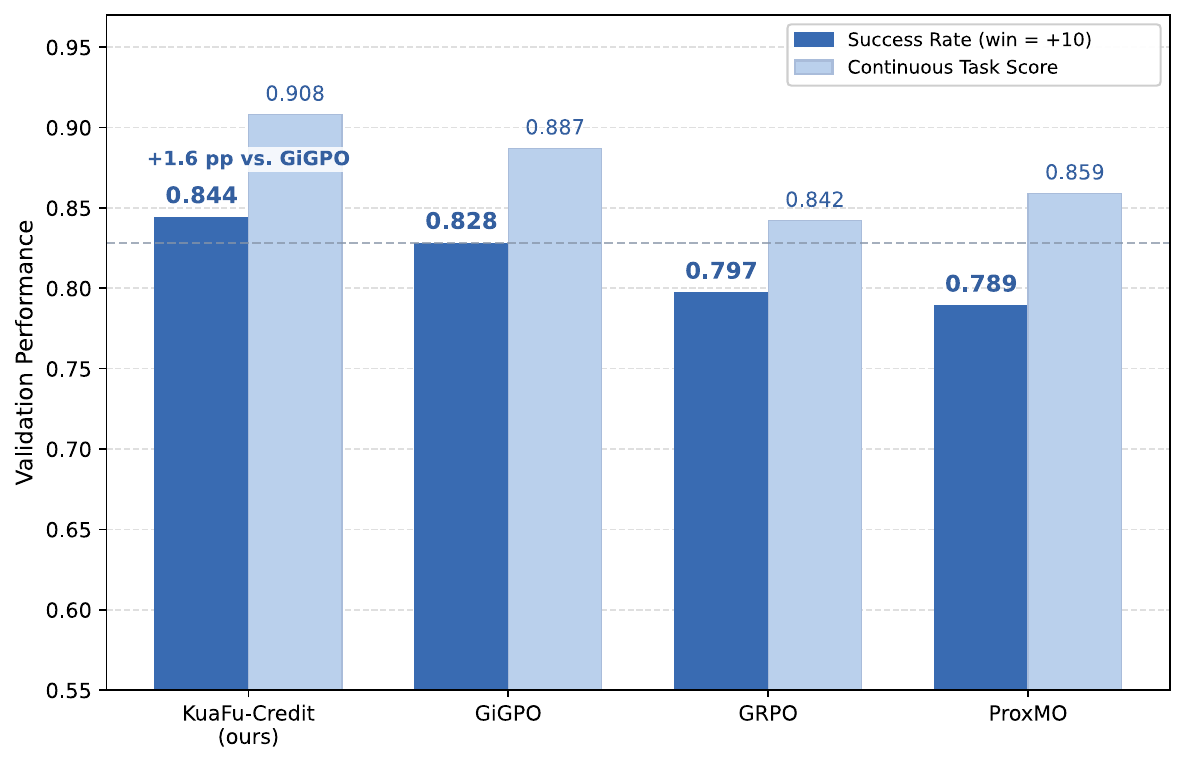}
\caption{\textbf{Figure 10: Generalization to WebShop with Qwen2.5-7B.} In each group, the left dark-blue bar shows sr, the fraction with \texttt{win=\allowbreak{}+10}, and the right light-blue bar shows continuous task\_score, using the same colors and metric definitions as Figure 9. All four algorithms share the base model and common hyperparameters and are trained for 400 steps; the only variable is the credit-assignment algorithm. On the larger base model, KuaFu-Credit again leads on both metrics, with sr 0.844 and score 0.908, exceeding GiGPO by 1.6 percentage points in sr and 2.1 percentage points in score. The dashed gray-blue line marks GiGPO\textquotesingle s sr. ProxMO was successfully reproduced at this scale, completing the four-algorithm comparison.}
\Description{WebShop comparison with Qwen2.5-7B}
\label{fig:10}
\end{figure*}

\begin{table}[htbp]
\caption{WebShop results with Qwen2.5-7B.}\label{tab:webshop-7b}
\centering
\small
\setlength{\tabcolsep}{3pt}
\renewcommand{\arraystretch}{1.18}
\begin{tabular}{@{}L{0.40000\dimexpr\columnwidth-4\tabcolsep\relax}L{0.31000\dimexpr\columnwidth-4\tabcolsep\relax}L{0.29000\dimexpr\columnwidth-4\tabcolsep\relax}@{}}
\toprule
Algorithm & Validation success rate (sr) & Continuous task score \\
\midrule
\textbf{KuaFu-Credit (ours)} & \textbf{0.844} & \textbf{0.908} \\
GiGPO, SOTA & 0.828 & 0.887 \\
GRPO & 0.797 & 0.842 \\
ProxMO & 0.789 & 0.859 \\
\bottomrule
\end{tabular}
\end{table}

\noindentparagraph*{KuaFu-Credit again leads on both metrics.} Its sr of 0.844 and score of 0.908 exceed GiGPO by \textbf{1.6} and \textbf{2.1 percentage points}, respectively. Its relative advantage from turn-level dual-axis credit assignment persists in a competitive setting where all four algorithms perform well, including GRPO at 0.797 and ProxMO at 0.789.
\noindentparagraph*{The advantage persists with a stronger base model and stronger baselines.} GiGPO itself improves substantially at 7B, from sr 0.773 to 0.828. The margin over it narrows to 1.6 percentage points, compared with 3.2 at 1.5B, but remains positive on both metrics. The size of the margin varies with baseline strength and run variance, while the top ranking is consistent at both scales.
\noindentparagraph*{The ranking is consistent with the main experiments.} At 7B, KuaFu-Credit \textgreater{} GiGPO \textgreater{} GRPO is consistent with KuaFu-Credit\textquotesingle s advantage over the baseline in Section 5.4 and holds at both 1.5B and 7B. Thus, the benefits of turn-level dual-axis credit assignment transfer consistently from user memory construction to e-commerce decision-making without diminishing with base-model scale.

\section*{6 Conclusion}\label{sec:conclusion}

We propose KuaFu-Credit, a reward-penalty-decoupled framework for turn-level credit assignment through differencing. It interpretably attributes trajectory-level rewards in multi-turn user memory RL to each turn\textquotesingle s quality improvement along the CSQ axis and violations along the CSP axis. Counterfactual differencing removes contamination from inherited memory and noise from changing inputs, while a \(\gamma_p\) curriculum counteracts collapse to empty memory output caused by the incentive to write less to incur fewer penalties. Experiments demonstrate that the value of a credit-assignment mechanism depends strongly on task difficulty: KuaFu-Credit consistently leads at moderate turn counts, whereas its \(\gamma_p\) curriculum variant, +Cur, overtakes it on longer tasks. In downstream incremental evaluation, KuaFu-Credit and +Cur improve over the SFT base model by 1.8 and 3.0 percentage points, respectively.

These gains arise from two structural advantages. First, \textbf{finer-grained reward signals}: advantages operate at turn level and support further object-level allocation through span credit, with weights driven by per-object assessments, making the contribution of each memory unit attributable. Second, \textbf{lower signal noise}: counterfactual differencing removes inherited-memory effects and noise from changing inputs, so that each turn\textquotesingle s reward reflects only its true contribution. Together, these properties ensure the precision and reliability of credit assignment and provide a trustworthy reward-signal foundation for continual learning of memory models in incremental settings.

\noindentparagraph*{Future directions.} First, \textbf{a closed-loop diagnostic feedback pipeline for training samples} will feed turn- and object-level credit signals back into data construction, identify low-credit turns and bad objects, and support targeted resampling and reannotation in a diagnose--repair--retrain loop. Second, \textbf{self-iteration through continual training} will perform rolling RL as new data arrive, allowing the memory model to continually update as user behavior evolves. Third, \textbf{reward-hacking prevention} will address vulnerabilities such as object-count inflation. We will introduce stricter verifiable constraints and adversarial checks to prevent exploitation of the reward signal over time.

\renewcommand{\bibsection}{%
  \section*{References}\label{sec:references}}
\bibliographystyle{ACM-Reference-Format}
\bibliography{references}

\clearpage
\onecolumn
\section*{Appendix A: Notation}\label{sec:appendix-a-notation}

\begingroup
\centering
\small
\setlength{\tabcolsep}{3pt}
\renewcommand{\arraystretch}{1.18}
\begin{tabular}{@{}L{0.27000\dimexpr\textwidth-2\tabcolsep\relax}L{0.73000\dimexpr\textwidth-2\tabcolsep\relax}@{}}
\toprule
Symbol & Meaning \\
\midrule
\texttt{τ} & A user\textquotesingle s trajectory of full-history construction followed by incremental turns \\
\texttt{T} & Number of turns in a trajectory \\
\texttt{r\_\allowbreak{}t}, \texttt{r\_\allowbreak{}q\^{}t}, \texttt{r\_\allowbreak{}p\^{}t} & Total, quality, and penalty rewards at turn t \\
\texttt{base} & Trajectory-level GRPO within-group z-score composition, \texttt{z\_\allowbreak{}q − z\_\allowbreak{}p} \\
\texttt{Δq\_\allowbreak{}t}, \texttt{Δp\_\allowbreak{}t} & Marginal changes in quality and penalties at turn t \\
\texttt{Δq\_\allowbreak{}cf\_\allowbreak{}t} & Counterfactual noise-removed increment evaluated under the same input \\
\(\gamma_q\), \(\gamma_p\) & Mixing weights for quality and penalty differences \\
\texttt{A\_\allowbreak{}t} & Advantage at turn t \\
\texttt{Ã\^{}E}, \texttt{A\^{}S\_\allowbreak{}t} & ProxMO episode-modulation and step-aggregation terms \\
\texttt{n\_\allowbreak{}obj}, \texttt{key\_\allowbreak{}ret\_\allowbreak{}po} & Number of objects and key-information retention rate \\
\texttt{spread} & Within-trajectory dispersion of turn-level advantages, the mean of max−min \\
\texttt{SA} & Turn-level agreement between sign(A\_t) and sign(Δq\_t−Δp\_t) \\
\texttt{cov\_\allowbreak{}k}, \texttt{cov\_\allowbreak{}f} & Key-fact coverage (M3/M4) / future-fact coverage \\
\texttt{dimf}, \texttt{struct\_\allowbreak{}lint} & Dimension-fit penalty and structural lint score \\
\texttt{std(\allowbreak{}reward)} & Within-group reward standard deviation, used as a stability reference \\
\(\gamma_p\) (\texttt{gp} in the implementation) & Penalty mixing weight in the \(\gamma_p\) curriculum, increasing monotonically from 0.27 to 1.0 over training steps and reaching its final value around step 130 \\
\bottomrule
\end{tabular}
\par\endgroup

\clearpage
\section*{Appendix B: Implementation Overview}\label{sec:appendix-b-implementation-overview}

\begingroup
\centering
\includegraphics[width=\textwidth]{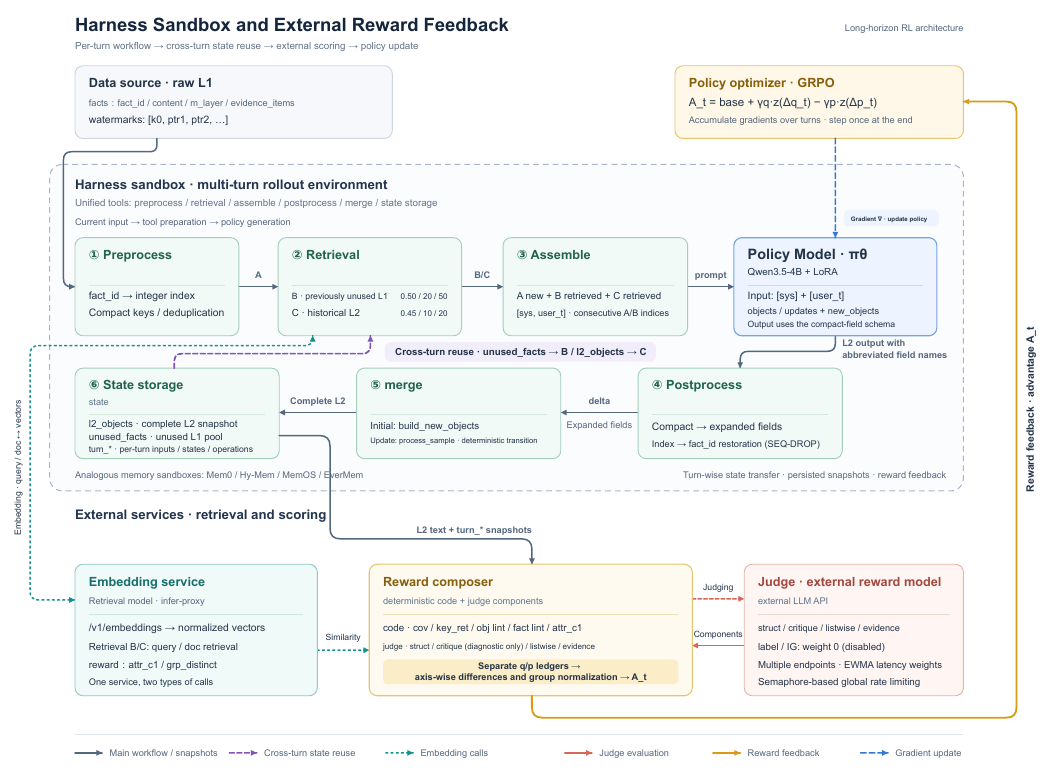}
\captionof{figure}{\textbf{Figure 11: Training harness sandbox architecture.} Turn-wise replay limits peak GPU memory to O(maximum sequence length per turn), independent of trajectory length. The CPU stores only turn-level token-text snapshots, reducing replay storage from hundreds of gigabytes for full activations to megabytes. Embedding similarity, used for retrieval and attr\_c1, and LLM judges for critique and listwise scoring run as external services outside the training loop and in parallel with rollout. Training and inference services are co-located on the same cluster. Compared with industry approaches to long-horizon agent RL that avoid keeping entire long trajectories in GPU memory, including full-segment replay in DeepSeek DSA, partial rollout in Kimi, and prefix-tree merging in MiniMax, our implementation partitions computation by turn and relies on the merge layer to maintain consistent state across turns.}
\Description{Training harness sandbox architecture}
\label{fig:11}
\par\endgroup

\end{document}